\pdfoutput=1
\documentclass[letterpaper]{article} 
\usepackage{aaai2027}  
\usepackage[hyphens]{url}  
\usepackage{graphicx} 
\usepackage{natbib}  
\usepackage{caption} 
\usepackage{algorithm}
\usepackage{algorithmic}

\usepackage{newfloat}
\usepackage{listings}
\DeclareCaptionStyle{ruled}{labelfont=normalfont,labelsep=colon,strut=off} 
\floatstyle{ruled}
\newfloat{listing}{tb}{lst}{}
\floatname{listing}{Listing}

\usepackage{booktabs}

\usepackage{xspace}
\newcommand{\method}{\mbox{ReCaP}\xspace}  
\usepackage{amsmath}
\usepackage{amssymb}
\usepackage{bm}
\usepackage{dblfloatfix} 
\providecommand{\aucr}{\ensuremath{\operatorname{AUC}_{r}}}

\title{
How Far Should a VLM Rely on the Query? \\ Calibrating the Reliability of Query Relevance for Visual Token Pruning}
\author{
    Jaehoon Lee\textsuperscript{\rm 1},
    Mingi Jung\textsuperscript{\rm 2},
    Eunji Kim\textsuperscript{\rm 3}\thanks{This work was done outside of Amazon.},
    Sungroh Yoon\textsuperscript{\rm 1,2,4}
}
\affiliations{
    \textsuperscript{\rm 1}Interdisciplinary Program in AI, Seoul National University\\
    \textsuperscript{\rm 2}Department of Electrical and Computer Engineering, Seoul National University\\
    \textsuperscript{\rm 3}Amazon\\
    \textsuperscript{\rm 4}AIIS, ASRI and INMC, Seoul National University
}

\copyrighttext{This is an extended version of the paper accepted to AAAI-27, including the appendix and additional results.} 
\begin{document}

\maketitle

\begin{abstract}
As Vision--Language Models (VLMs) scale to handle higher resolutions and longer contexts, visual tokens increasingly dominate their prefill computational cost. Recent training-free pruning methods reduce this cost by selecting tokens according to their relevance to the input query, typically measured in a lightweight vision--text embedding space. However, we show that this query-relevance-based selection can inadvertently preserve misleading visual evidence. In particular, query relevance is highly effective when the queried content is visually present, but becomes harmful when it is absent, as the pruning mechanism may overemphasize spurious visual cues that merely resemble the query.
Our analysis further reveals that the reliability of query relevance cannot be determined from selection-time signals for individual inputs. We instead calibrate how strongly each model should rely on it on average.
Based on this insight, we introduce ReCaP, a training-free framework that integrates query relevance with query-agnostic visual saliency according to an empirically calibrated reliability score. Using a small unlabeled calibration set, ReCaP estimates a model-specific score that reflects how reliably query relevance identifies prediction-influential visual tokens. ReCaP then uses this score to geometrically fuse query relevance with saliency, mitigating spurious query-aligned signals while preserving visually important evidence. A conditional determinantal point process (DPP) selects a diverse subset under a fixed token budget.
\method{} consistently outperforms the existing methods across diverse VLM backbones and budgets, reducing prefill FLOPs by $2.9\times$ on Qwen3-VL-8B while retaining up to $92.0\%$ of its original performance.
\end{abstract}

\begin{links}
    \link{Code}{https://github.com/jayaylee/ReCaP}
\end{links}

\section{Introduction}
\label{sec:intro}


Vision--Language Models (VLMs) have advanced rapidly and are now applied across a broad range of visual understanding tasks
\citep{llava,llava15,gemma3,qwen3vl}. 
The most recent gains come largely from richer visual input: models that accept higher-resolution, multi-image, and native-resolution images resolve far more of what they see \citep{llavanext,qwen3vl}. 
The cost is paid in tokens---hundreds to thousands per image---which inflate prefill latency, attention cost, and KV-cache memory.

Training-free visual token pruning mitigates this computational burden by extracting a highly informative subset of visual tokens prior to Large Language Model (LLM) inference. Early approaches attempted to retain the most meaningful tokens by relying on the vision encoder's intrinsic saliency~\citep{visionzip,prumerge}, feature-similarity-based diversity~\cite{divprune}, or a combination thereof~\cite{vispruner}. However, because the optimal token combination remains inherently unknown before LLM processing, these methods suffer from a fundamental limitation: they are entirely agnostic to the input query. Recent advancements have sought to overcome this by extracting query relevance within a lightweight vision--text space prior to the LLM layers~\cite{cdpruner,crisprune,coin}. Nevertheless, the accuracy and reliability of this pre-LLM query relevance have not been rigorously verified.
\begin{figure}[t]
  \centering
  \includegraphics[width=\columnwidth]{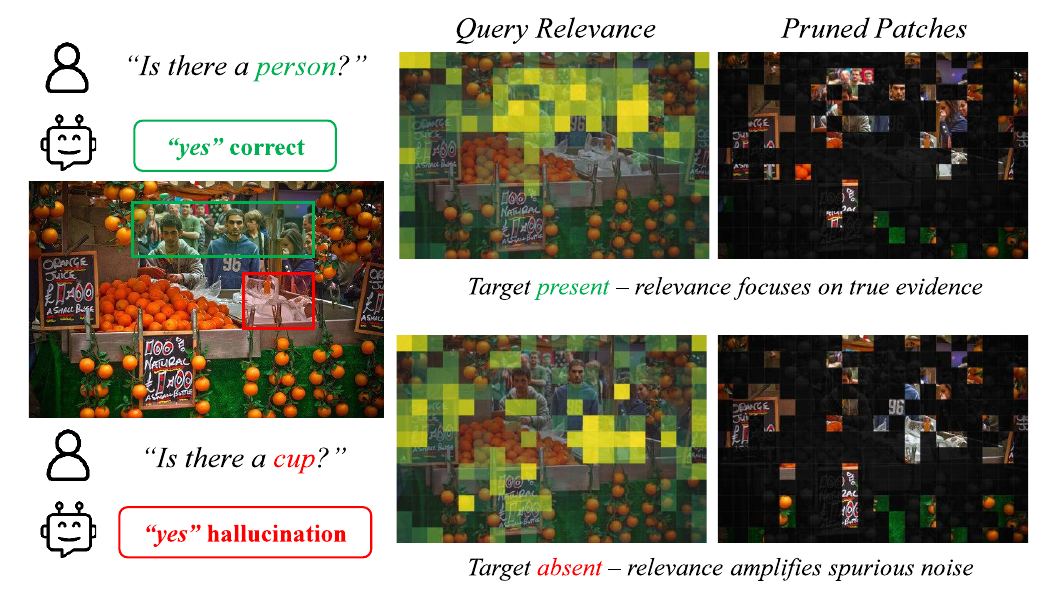}
  \caption{
  The vulnerability of relevance-driven pruning (\mbox{Qwen3-VL-8B}, $m{=}64$). Query relevance correctly locks onto true evidence when the target is present (\textbf{top}), but triggers failure by amplifying spurious signals when the target is absent (\textbf{bottom}).}

  \label{fig:thumbnail}
\end{figure}

In this work, we reveal a vulnerability in relying solely on this pre-LLM query relevance. As illustrated in Fig.~\ref{fig:thumbnail}, when the queried object is present in the image, the metric accurately highlights the corresponding region. Conversely, when the object is absent, the reliance on simple feature similarity forces the metric to highlight merely the most visually similar tokens. This inadvertently feeds the model a misleading subset of visual tokens, acting as a confounding factor. Our empirical analysis corroborates this phenomenon: while query-aware pruning significantly improves performance when the queried content exists, it induces substantial degradation otherwise. Although dynamically estimating the reliability of query relevance per input would be ideal, doing so at the pre-LLM stage is practically infeasible. We evaluated various pre-inference model signals to predict this reliability, but none proved effective. 
This observation motivates us to formulate the problem not as dynamically estimating the reliability of query relevance for each input, but as systematically calibrating how strongly the pruning mechanism should rely on query relevance on average.
We propose \method{}, a training-free visual token pruning method that measures query relevance reliability to optimally weight and geometrically fuse query relevance with vision encoder saliency. On a small, unlabeled calibration set, we compute the gradient-based answer influence to identify the visual tokens the model actually utilizes when generating a response. We then quantify the query relevance reliability by measuring how well, on average, the pre-LLM query relevance tracks these highly influential tokens. Adopting this reliability directly as a fusion weight, \method{} combines query relevance and query-agnostic vision encoder saliency via a geometric mixture, so that a token ranks highly only when supported by both signals: relevance contributes task-aware cues, while saliency favors visually prominent structures. Weighting the query relevance only as far as its reliability warrants regularizes the selection, limiting how much of the budget relevance alone would spend on look-alike regions when the queried object is absent. Finally, the fused scores enter a conditional determinantal point process (DPP) to concurrently suppress redundancy. \method{} consistently outperforms the existing methods across diverse VLM backbones and budgets, reducing prefill FLOPs by $2.9\times$ on \mbox{Qwen3-VL-8B} while retaining up to $92.0\%$ of its original performance.

Our contributions are threefold:
\begin{itemize}
\item We demonstrate that pre-LLM query relevance is not universally reliable and infeasible to estimate per query, necessitating an average reliability calibration.
\item We propose \method{}, a training-free pruning method that leverages this calibrated reliability to optimally fuse task-aware query relevance with query-agnostic visual saliency via a geometric mixture.
\item Cross-model evaluations and comprehensive ablations validate the structural efficacy and robust generalizability of \method{}, confirming its consistent performance superiority across diverse VLM architectures and budgets.
\end{itemize}
\section{Related Work}
\label{sec:related}

\subsection{Vision--Language Models}
VLMs have become the standard for visual understanding by equipping LLMs with visual perception. They typically connect a vision encoder and an LLM via a projector, a paradigm pioneered by Flamingo and BLIP \citep{flamingo,blip} and refined by LLaVA \citep{llava,llava15}.
Whereas these early models consumed a single image at a fixed resolution, recent models such as LLaVA-NeXT \citep{llavanext}, LLaVA-OneVision \citep{llavaonevision}, Gemma~3 \citep{gemma3}, and Qwen3-VL \citep{qwen3vl} handle higher-resolution, multi-image, and even native-resolution inputs. 
While these advances enhance visual understanding, the resulting surge in visual tokens dominates inference compute and memory, driving the need for visual token pruning.

\subsection{Training-Free Visual Token Pruning}

Training-free pruning methods differ chiefly in the signals used to identify surviving tokens, as the exact subset required by a query is unknowable prior to LLM inference. Query-agnostic methods bypass this uncertainty by scoring tokens entirely from the visual side. For instance, FastV \citep{fastv} uses LLM attention, which carries positional bias and breaks under fused kernels \citep{flashattn}. Overcoming this, VisionZip \citep{visionzip}, VisPruner \citep{vispruner}, and DivPrune \citep{divprune} extract saliency or diversity directly from the vision encoder.

More recently, query-aware methods have emerged to isolate task-specific visual cues by measuring the similarity between visual tokens and the query before the LLM. However, these approaches lack a rigorous exploration of when and to what extent this pre-LLM query relevance should be relied upon. CDPruner~\cite{cdpruner} applies query relevance indiscriminately, actively misleading the model when the queried content is absent. CrisPrune~\cite{crisprune} and CoIn~\cite{coin} attempt to regularize this by mixing query relevance with visual saliency, CoIn additionally favoring tokens that cover the feature space, but both set the mixing weight by hand rather than measuring how reliable query relevance is for the model at hand. CrisPrune, in particular, shares a single hand-tuned weight across backbones. Consequently, current methods fail to systematically calibrate the model's reliance on query relevance, leaving token selection either vulnerable to hallucinations or constrained by heuristic convention.

\section{Preliminaries}
\label{sec:prelim}

\subsection{Visual Token Pruning}
A VLM maps an image to $n$ visual tokens, $H_v=\{h_1,\ldots,h_n\}$ with $h_i\in\mathbb R^{d}$.
The underlying LLM conditions on these and textual query tokens $H_q$ to generate a response $y$ from the frozen distribution $p(y\mid H_v,H_q)$.
Training-free pruning selects a subset $\tilde H_v\subset H_v$ of size $m\ll n$ to approximate this distribution,
$p(y\mid\tilde H_v,H_q)\approx p(y\mid H_v,H_q)$.

We formulate this through a leave-one-out criterion.
Let $\hat y$ be the model's greedy response given $H_v$.
The utility of a token $h_i$ under query $H_q$ is the log-probability drop of generating $\hat y$ upon its removal:
\begin{equation}
\label{eq:utility}
u_i(H_q)
\;=\;
\log
\frac{p\!\left(\hat y\mid H_v,H_q\right)}
{p\!\left(\hat y\mid H_v\!\setminus\!\{h_i\},H_q\right)}.
\end{equation}
This utility $u_i(H_q)$ provides the ideal reference ranking.
However, it is unavailable during inference as it requires an ungenerated response and $n$ forward passes.
Existing methods thus rely on inexpensive proxies, typically the vision encoder's inherent saliency~\cite{visionzip, vispruner} or pre-LLM vision--text similarity~\cite{cdpruner,crisprune,coin}.

\subsection{Query Relevance and Saliency}
\label{sec:prelim:relsal}
For each token $h_i$, query relevance $r_i$ is the cosine similarity in the shared vision--text space between $h_i$ and the mean of the query text tokens, leveraging the contrastive vision encoder's paired text tower~\citep{radford2021clip,zhai2023siglip}.
Saliency $s_i$ is a query-agnostic attention score assigned to $h_i$, extracted from the vision encoder layer that feeds into the LLM.

Crucially, $r_i$ and $s_i$ are lightweight heuristics. Because they bypass the LLM's cross-modal dynamics, how faithfully they preserve the true utility ordering $u_i(H_q)$ fundamentally limits their pruning effectiveness.

\section{Motivation and Analysis}
\label{sec:motivation}

\subsection{Query Relevance Is Not Uniformly Reliable}
\label{sec:motivation:failure}

Relying on query relevance posits that similarity metrics effectively isolate required visual evidence. However, this premise fails when the queried content is absent from the image. Constrained by a fixed token budget, similarity-based pruning cannot yield an empty set; instead, it erroneously allocates capacity to irrelevant distractors. Consequently, the utility of query relevance diverges significantly depending on the context. While it successfully extracts genuine evidence in positive instances, it induces a confirmation bias in negative instances by saturating the budget with misleading features. We therefore hypothesize that query relevance serves as a robust signal for positive samples, but actively degrades token selection in negative ones.
\begin{figure}[t]
  \centering
  \includegraphics[width=\columnwidth]{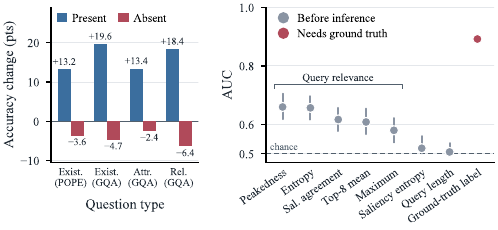}
  \caption{
  When query relevance helps and whether it can be predicted (\mbox{Qwen3-VL-8B}, $m{=}32$). \textbf{Left:} Accuracy change from query-aware selection by question family and whether queried content is present. \textbf{Right:} AUC of signals predicting this benefit on POPE instances whose correctness flips.}
  \label{fig:analysis}
\end{figure}

\paragraph{Query relevance is beneficial only when the queried content is present.}
To test this hypothesis, we evaluate on fine-grained visual question answering tasks~\cite{li2023pope,hudson2019gqa} where ground-truth labels indicate the presence or absence of queried objects, attributes, and relations.
Using the conditional-DPP selection from CDPruner~\citep{cdpruner}, we compare its default query-guided pruning against a diversity-only baseline where query relevance is disabled.
While it enhances accuracy by up to $+19.6$ percentage points on positive instances, it degrades performance by up to $-6.4$ points on negative ones.
This accuracy drop on negative instances is mechanical: when the target is absent, forcing the pruning budget onto tokens that merely resemble the missing object actively misleads the model into fabricating a false-positive detection. 
Thus, query relevance cannot be treated as a universally reliable signal, as its reliability is strictly conditional.

\subsection{Relying on the Query as a Decision Problem}
\label{sec:motivation:decision}
Given the conditional reliability of query relevance demonstrated above, an ideal pruning policy should adaptively determine whether to utilize this signal for each input prior to token selection.
However, making this decision optimally requires prior knowledge of the target's presence---essentially demanding the solution to the downstream task before inference.
To circumvent this reliance on an unavailable oracle, we investigate whether selection-time statistics can serve as practical proxies to estimate when to incorporate the query signal.

\paragraph{Reliability cannot be determined per input.}
On the POPE benchmark under a fixed pruning budget of $m{=}32$, we isolate $895$ instances where applying query relevance (as in Sec.~\ref{sec:motivation:failure}) flips the model's final answer compared to the relevance-disabled baseline.
We categorize these instances based on whether the query relevance signal was beneficial or harmful. 
To test if we can predict this outcome pre-inference, we evaluate various selection-time signals (e.g., relevance distribution sharpness, agreement with saliency; full details are given in App.~\ref{app:signals}) by their ability to separate these two labels. 
However, none of the candidates prove highly discriminative: the best signal achieves an AUC of $0.66$, falling significantly short of the $0.89$ ceiling set by the ground-truth label (Fig.~\ref{fig:analysis}, right).

This lack of a reliable per-input proxy demonstrates that adaptively estimating the reliance on query relevance for each instance is unfeasible. 
When an unpredictable varying quantity cannot be determined on a per-sample basis, its statistical expectation serves as a practical constant substitute. 
Accordingly, rather than attempting to estimate the reliability of query relevance for each input, we calibrate how strongly the pruning mechanism should rely on query relevance on average.

\begin{figure*}[t]
  \centering
  \includegraphics[width=\linewidth]{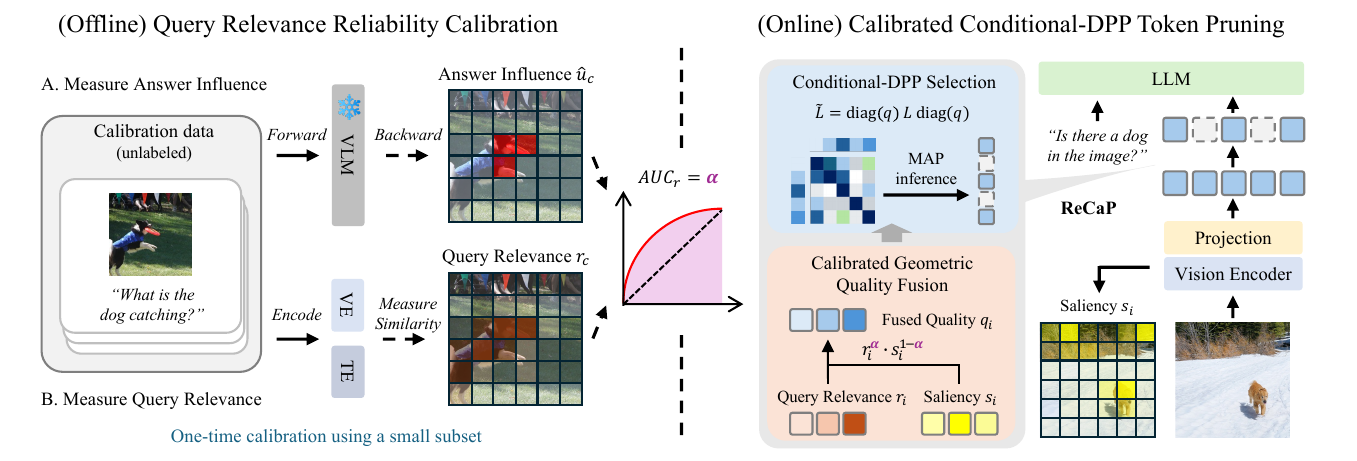}
  \caption{Overview of \textbf{\method{}}. (Offline) A lightweight gradient-based calibration measures the expected reliability ($\alpha$) of query relevance. (Online) This globally calibrated $\alpha$ dictates the geometric fusion of query relevance and query-agnostic saliency, providing a necessary counterbalance against confirmation bias. A conditional DPP then utilizes these fused qualities to select a high-utility, non-redundant visual token subset for the LLM.}
  \label{fig:main}
\end{figure*}

\section{Methodology}
\label{sec:method}
We propose \textbf{Re}liability-\textbf{Ca}librated Visual Token \textbf{P}runing (\method{}), a training-free framework that calibrates and systematically integrates the expected reliability of query relevance.
As depicted in Fig.~\ref{fig:main}, the method consists of two stages.
First, an offline calibration stage evaluates query relevance as an indicator of the visual tokens that actively dictate the model's final predictions, deriving an empirical reliability score to serve as a global fusion weight (Sec.~\ref{sec:method:calib}).
Second, an online pruning stage selects a fixed token budget using a conditional DPP.
Crucially, the quality term for this conditional DPP is formulated through a geometric fusion of query relevance and query-agnostic saliency, parameterized by the calibrated $\alpha$ (Sec.~\ref{sec:method:select}).


\subsection{Query Relevance Reliability Calibration}
\label{sec:method:calib}
Sec.~\ref{sec:motivation:decision} identifies the ideal reliance weight as the expected reliability of query relevance.
However, exact measurement requires the token utility from Eq.~\eqref{eq:utility}, which is intractable at selection time as it depends on an ungenerated answer.
We therefore approximate this expectation offline on a small calibration set $\mathcal C$ of unlabeled image--query pairs.
Specifically, we estimate the \textit{answer influence} of each token---a computationally efficient surrogate for its utility to the model's own generated response~\citep{wang2025gacd}---and then quantify how faithfully query relevance aligns with this influence.

For each calibration pair, the model decodes its greedy response $\hat y$ using all visual tokens $H_v$, serving as a pseudo-target.
To circumvent the intractable leave-one-out evaluation of utility, we adopt a first-order Taylor expansion~\cite{molchanov2017taylor,shrikumar2016inputgrad,michel2019heads}.
Computed efficiently via a single backward pass, this approximates the effect of removing a token $h_i$ by the inner product of its representation and the gradient of the log-probability of $\hat y$.
This yields the absolute answer influence $\hat u_i$, which acts as a direct measure of token utility:
\begin{equation}
\label{eq:gradinput}
\hat u_i
=
\sum_{l\in\mathcal L}
\left\lvert
\left\langle
h_i^{(l)},
\nabla_{h_i^{(l)}}
\log p\!\left(\hat y\mid H_v,H_q\right)
\right\rangle
\right\rvert .
\end{equation}
Here, the superscript $l$ and the set $\mathcal L$ index the specific LLM layers where the visual token $h_i$ is injected~\cite{qwen3vl}.
Taking the magnitude ensures that tokens strongly dictating the prediction---whether by supporting or suppressing the generated answer---register as highly influential~\citep{molchanov2019importance}.

We then assess how reliably query relevance identifies these high-utility tokens.
For each instance $c$, we assign binary labels $z_c$ to the tokens in the top decile of $\hat u_c$.
The expected reliability is quantified by the macro-averaged AUC of the query relevance scores $r_c$ against these labels over $\mathcal C$:
\begin{equation}
\label{eq:aucr}
\aucr
=
\frac{1}{|\mathcal C|}
\sum_{c\in\mathcal C}
\operatorname{AUC}\!\left(r_c,z_c\right).
\end{equation}
This formulation serves as an operational proxy for the theoretical mean reliability in Sec.~\ref{sec:motivation:decision}.
Bounded in $[0,1]$ and specific to the model, this parameter-free calibration rigorously evaluates the model's internal sensitivities.
Ultimately, this produces a single constant adopted directly as the global fusion weight $\alpha = \aucr$.

\begin{table*}[t]
\centering
\small
\setlength{\tabcolsep}{4pt}
\renewcommand{\arraystretch}{1.1}
\begin{tabular}{lccccccccccc}
\toprule
\textbf{Method}
& \textbf{MME} & \textbf{POPE} & \textbf{SQA} & \textbf{MMB} & \textbf{MMMU} & \textbf{GQA}
& \textbf{AI2D} & \textbf{VQA\textsuperscript{T}} & \textbf{OCRB} & \textbf{DocVQA} & \textbf{Rel.} \\
\midrule
\multicolumn{12}{c}{\textit{Upper Bound, Full Resolution ($\leq$2{,}048 Tokens)}} \\
\midrule
\mbox{Qwen3-VL-8B} & 1735.6 & 88.3 & 94.6 & 84.6 & 50.9 & 61.8 & 83.4 & 80.4 & 86.5 & 95.1 & 100.0\% \\
\midrule
\multicolumn{12}{c}{\textit{Retain 128 Visual Tokens}} \\
\midrule
FastV~\cite{fastv}         & 1657.5 & 86.4 & 91.6 & 83.7 & 47.7 & 58.9 & 76.6 & 63.4 & 55.3 & 24.3 & 83.8\% \\
DivPrune~\cite{divprune}   & 1681.5 & 88.3 & 90.9 & 84.2 & 49.9 & 60.9 & 79.7 & 70.2 & 67.8 & 41.4 & 89.4\% \\
VisionZip~\cite{visionzip} & 1709.8 & 87.8 & 93.3 & 83.8 & 50.3 & 61.3 & 80.5 & 67.6 & 68.8 & 51.0 & 90.8\% \\
VisPruner~\cite{vispruner} & 1697.0 & 88.1 & 94.0 & 83.8 & 50.1 & 60.9 & 81.4 & 70.7 & 69.8 & 54.9 & 91.7\% \\
CDPruner~\cite{cdpruner}   & 1721.3 & 88.6 & 90.9 & 83.9 & 50.0 & 61.3 & 80.9 & 71.7 & 62.2 & 42.2 & 89.5\% \\
CoIn~\cite{coin}           & 1697.1 & 88.4 & 91.3 & 83.9 & 50.2 & 61.3 & 80.7 & 66.9 & 66.2 & 40.6 & 89.1\% \\
CrisPrune~\cite{crisprune} & 1714.5 & 87.7 & 90.0 & 83.5 & 49.2 & 60.5 & 79.5 & 70.4 & 63.0 & 39.8 & 88.4\% \\
\textbf{\method{}} & 1718.1 & 88.3 & 92.5 & 84.1 & 49.9 & 61.7 & 81.2 & 74.5 & 69.8 & 52.6 & \textbf{92.0\%} \\
\midrule
\multicolumn{12}{c}{\textit{Retain 64 Visual Tokens}} \\
\midrule
FastV~\cite{fastv}         & 1537.4 & 81.0 & 84.7 & 78.6 & 45.8 & 53.4 & 71.1 & 54.5 & 36.7 & 17.2 & 75.3\% \\
DivPrune~\cite{divprune}   & 1628.3 & 86.7 & 86.6 & 82.2 & 49.6 & 59.3 & 75.1 & 64.4 & 55.2 & 27.2 & 83.7\% \\
VisionZip~\cite{visionzip} & 1630.9 & 86.7 & 88.4 & 82.1 & 49.2 & 58.8 & 75.0 & 56.2 & 53.4 & 32.5 & 83.1\% \\
VisPruner~\cite{vispruner} & 1665.2 & 87.3 & 89.8 & 81.7 & 49.6 & 58.9 & 77.8 & 61.8 & 56.1 & 35.0 & 85.1\% \\
CDPruner~\cite{cdpruner}   & 1701.5 & 88.9 & 87.5 & 81.6 & 50.1 & 60.5 & 77.2 & 65.8 & 50.4 & 29.4 & 84.8\% \\
CoIn~\cite{coin}           & 1610.7 & 87.2 & 88.5 & 81.4 & 49.6 & 59.6 & 76.1 & 58.3 & 54.6 & 25.6 & 82.9\% \\
CrisPrune~\cite{crisprune} & 1654.0 & 84.8 & 85.0 & 79.7 & 48.0 & 56.9 & 74.4 & 61.2 & 46.0 & 23.2 & 80.5\% \\
\textbf{\method{}}   & 1720.6 & 88.6 & 89.0 & 82.4 & 48.8 & 61.0 & 78.3 & 68.8 & 58.1 & 37.3 & \textbf{87.1\%} \\
\midrule
\multicolumn{12}{c}{\textit{Retain 32 Visual Tokens}} \\
\midrule
FastV~\cite{fastv}         & 1317.5 & 71.2 & 79.1 & 69.4 & 47.9 & 48.0 & 67.3 & 48.0 & 23.5 & 13.7 & 67.6\% \\
DivPrune~\cite{divprune}   & 1491.7 & 83.4 & 81.6 & 76.6 & 47.6 & 55.8 & 69.9 & 57.3 & 45.0 & 17.7 & 76.7\% \\
VisionZip~\cite{visionzip} & 1478.0 & 83.8 & 85.1 & 79.6 & 48.6 & 54.7 & 70.7 & 50.0 & 39.2 & 21.3 & 76.3\% \\
VisPruner~\cite{vispruner} & 1511.1 & 83.2 & 86.6 & 79.0 & 47.8 & 54.9 & 72.4 & 54.4 & 44.3 & 22.2 & 77.8\% \\
CDPruner~\cite{cdpruner}   & 1663.1 & 89.0 & 85.4 & 77.4 & 48.6 & 59.1 & 73.5 & 59.1 & 38.8 & 20.4 & 79.8\% \\
CoIn~\cite{coin}           & 1497.6 & 83.9 & 86.2 & 76.4 & 48.3 & 56.5 & 70.3 & 50.5 & 38.6 & 16.2 & 75.8\% \\
CrisPrune~\cite{crisprune} & 1423.8 & 75.9 & 80.7 & 71.6 & 46.4 & 51.0 & 68.8 & 51.9 & 31.1 & 14.2 & 71.0\% \\
\textbf{\method{}}   & 1685.7 & 88.3 & 86.9 & 79.5 & 48.3 & 59.1 & 73.8 & 60.3 & 47.8 & 25.1 & \textbf{81.9\%} \\
\bottomrule
\end{tabular}
\caption{Comparison with existing visual token compression methods on
\textbf{\mbox{Qwen3-VL-8B}} across ten vision--language benchmarks under three
visual-token budgets. \textbf{Rel.} denotes the relative performance compared to the full-token upper bound.}
\label{tab:main8b}
\end{table*}

\subsection{Calibrated Conditional-DPP Token Pruning}
\label{sec:method:select}

Given the calibrated weight $\alpha$, \method{} computes the fused quality score $q_i$ for each token $h_i$ by geometrically combining its query relevance $r_i$ and query-agnostic saliency $s_i$:
\begin{equation}
\label{eq:pool}
q_i = r_i^{\alpha}\,s_i^{1-\alpha},
\qquad \alpha\in[0,1].
\end{equation}
In this formulation, query-agnostic saliency acts as an empirical counterweight to the confirmation bias of query relevance.
Because it favors visually prominent structures regardless of the query, it tends to keep the pruning budget from concentrating on look-alike distractors when the queried target is absent (App.~\ref{app:swap}). It is a fallback rather than a guarantee, since salient but irrelevant regions can attract it as well (Fig.~\ref{fig:qual}, top).
Thus, $\alpha$ blends the query relevance $r_i$ with the vision encoder saliency $s_i$ according to the expected reliability of query relevance.

The geometric formulation in Eq.~\eqref{eq:pool} offers two key advantages. First, it smoothly interpolates between both signals as a log-space weighted average. Second, it operates as a soft logical \textsc{and} requiring support from both metrics to rank highly. This inherently prevents either signal from overpowering the other, an advantage empirically validated against arithmetic fusion in Sec.~\ref{sec:ablation}.

We embed these fused qualities $q_i$ into a conditional DPP to jointly optimize for usefulness and feature diversity, following \cite{cdpruner,crisprune}.
Let $L\in\mathbb R^{n\times n}$ be the Gram matrix of the $\ell_2$-normalized visual tokens, where $L_{ij}$ denotes the cosine similarity between $h_i$ and $h_j$.
We construct the quality-weighted conditional kernel
\begin{equation}
\label{eq:kernel}
\tilde L
=
\operatorname{diag}(q)\,
L\,
\operatorname{diag}(q),
\end{equation}
where the vector $q$ collects the individual quality scores $q_1,\ldots,q_n$.
The kernel is conditional because these qualities inherently carry the query relevance.
\method{} then extracts the budget-sized subset $\tilde H_v^{\star}$ that maximizes the log-determinant of the principal submatrix $\tilde L_{\tilde H_v}$:
\begin{equation}
\label{eq:map}
\tilde H_v^{\star}
=
\operatorname*{arg\,max}_{\tilde H_v\subset H_v,\;|\tilde H_v|=m}
\log\det\!\left(\tilde L_{\tilde H_v}\right).
\end{equation}
Solved via fast greedy MAP inference~\cite{chen2018fast}, this objective natively favors high-quality tokens while actively penalizing redundancy.
At deployment, the globally calibrated $\alpha$ is applied uniformly, and the selected visual subset $\tilde H_v^{\star}$ is concatenated directly with the query text tokens $H_q$ to generate the final response $y \sim p(y\mid\tilde H_v^{\star},H_q)$.

\section{Experimental Results}
\label{sec:experiments}

\subsection{Experimental Setup}
\label{sec:exp:setup}

\subsubsection{Models}
We validate \method{} on a diverse set of VLMs spanning different model families, parameter scales, and architectural generations: \mbox{Qwen3-VL-8B} and Qwen3-VL-4B~\cite{qwen3vl}, LLaVA-1.5-7B~\cite{llava15}, and LLaVA-NeXT-7B~\cite{llavanext}.
Our in-depth study centers on \mbox{Qwen3-VL-8B}, a recent and widely adopted open VLM that delivers strong performance at an accessible scale, and evaluates it on the full benchmark suite.
The other backbones serve as generalization checks on a reduced six-benchmark suite.

\subsubsection{Benchmarks}
We evaluate on ten vision--language benchmarks spanning general perception and reasoning (MME, MMBench)~\cite{fu2025mme,liu2024mmbench},
knowledge-intensive and diagram understanding (MMMU, ScienceQA, AI2D)~\cite{yue2024mmmu,lu2022scienceqa,kembhavi2016ai2d}, object hallucination (POPE)~\cite{li2023pope}, compositional VQA (GQA)~\cite{hudson2019gqa}, and text- and document-centric understanding (TextVQA, OCRBench, DocVQA)~\cite{singh2019textvqa,liu2024ocrbench,mathew2021docvqa}.
Cross-model comparisons use the six benchmarks jointly supported by all backbones---MME, POPE, ScienceQA, MMBench, TextVQA, and GQA---to
preserve broad task coverage under a common evaluation protocol.

\subsubsection{Baselines}
We compare against seven representative training-free pruning methods that cover the principal quality-signal paradigms. FastV~\cite{fastv} derives saliency from LLM attention, VisionZip~\cite{visionzip} combines encoder-based saliency with token merging, VisPruner~\cite{vispruner} integrates saliency and diversity, and DivPrune~\cite{divprune} relies solely on feature-space diversity. CDPruner~\cite{cdpruner} employs query relevance within a conditional DPP, while CrisPrune~\cite{crisprune} and CoIn~\cite{coin} combine query relevance with saliency. Since no official code is available for CrisPrune and CoIn, we reimplemented both methods following their papers.

%

\subsubsection{Implementation Details} 
\label{sec:exp:impl}
All experiments are conducted on a single NVIDIA A40 GPU. Following standard practices in the literature, Qwen3-VL and LLaVA backbones are evaluated using the \texttt{lmms-eval} framework~\cite{lmmseval} and the official LLaVA harness, respectively. 
For calibration (Sec.~\ref{sec:method:calib}), we construct a set of up to $1{,}200$ unlabeled image--query pairs by randomly sampling $200$ inputs from each of the six shared benchmarks (MME, POPE, ScienceQA, MMBench, TextVQA, and GQA) without requiring any ground-truth labels.
The sign of query relevance is fixed per encoder family: the cosine similarity is used as is for SigLIP and negated for CLIP, whose dense patch-level similarity anti-localizes (App.~\ref{app:impl}). 

\subsection{Main Results}
\label{sec:exp:main}
Every method operates under fixed budgets of $m\in\{32,64,128\}$ retained visual tokens, and we report the mean retention score, the per-benchmark average of a
method's score relative to the unpruned model.

\subsubsection{Comparison with Existing Methods}
Tab.~\ref{tab:main8b} shows that \method{} achieves the highest mean retention at all three budgets, with its largest advantage under the tightest budget, reaching $\bm{+2.1}$ points at $m{=}32$, on \mbox{Qwen3-VL-8B}. The strongest competing method also changes with budget, from query-relevance-based CDPruner at $m{=}32$ to saliency-and-diversity-based VisPruner at larger budgets.
This shift indicates that neither query relevance nor query-agnostic saliency is uniformly sufficient, whereas \method{} explicitly calibrates and fuses the two signals to remain robust across compression levels.
The per-benchmark results further show that this aggregate advantage is not driven by a single task category.

\newcommand{\up}[1]{\textcolor{black}{$\mathbf{\uparrow\!#1}$}}
\newcommand{\upavg}[1]{\textcolor{black}{$\mathbf{\uparrow\!#1}$}}
\begin{table}[t]
\centering
\small
\setlength{\tabcolsep}{5pt}
\begin{tabular}{@{}lccccc@{}}
\toprule
\textbf{Model} & $\boldsymbol{\alpha}$ & \textbf{32} & \textbf{64} & \textbf{128} & \textbf{Avg.}\ $\boldsymbol{\Delta}$ \\
\midrule
LLaVA-1.5-7B
& .683
& \begin{tabular}{@{}c@{}}95.0\\[-1pt]\up{0.2}\end{tabular}
& \begin{tabular}{@{}c@{}}96.8\\[-1pt]\up{0.8}\end{tabular}
& \begin{tabular}{@{}c@{}}97.9\\[-1pt]\up{0.2}\end{tabular}
& \upavg{0.4} \\
\cmidrule{1-6}
LLaVA-NeXT-7B
& .644
& \begin{tabular}{@{}c@{}}97.1\\[-1pt]\up{0.4}\end{tabular}
& \begin{tabular}{@{}c@{}}98.6\\[-1pt]\up{0.3}\end{tabular}
& \begin{tabular}{@{}c@{}}99.8\\[-1pt]\up{0.7}\end{tabular}
& \upavg{0.5} \\
\cmidrule{1-6}
Qwen3-VL-4B
& .639
& \begin{tabular}{@{}c@{}}93.2\\[-1pt]\up{1.5}\end{tabular}
& \begin{tabular}{@{}c@{}}96.4\\[-1pt]\up{1.7}\end{tabular}
& \begin{tabular}{@{}c@{}}98.3\\[-1pt]\up{0.3}\end{tabular}
& \upavg{1.2} \\
\bottomrule
\end{tabular}
\caption{Cross-model generalization on three different model architectures. 
Each cell reports \method{}'s relative performance \textbf{Rel.\ (\%)}, with the margin over the \textbf{strongest baseline} shown below; columns give the token budget $m$.}
\label{tab:cross}
\end{table}

\begin{figure}[t]
\centering
\includegraphics[width=0.75\columnwidth]{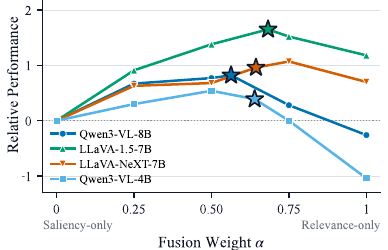}
\caption{Fusion-weight sensitivity across backbones. 
The $y$-axis reports each sweep point as its gain over the same backbone's saliency-only score ($\alpha{=}0$), so all curves start at $0$.
Stars mark the independently calibrated deployment weights, off-grid points threaded onto each backbone's curve.}
\label{fig:alpha}
\end{figure}

\subsubsection{Cross-Model Generalization}
We further investigate the generalizability of our approach across different backbones. Tab.~\ref{tab:cross} extends our evaluation to three additional models, directly setting $\alpha$ to each model's calibrated reliability. \method{} consistently ranks first across all model and budget configurations, demonstrating robustness across diverse encoder families and architectural generations. Including \mbox{Qwen3-VL-8B}, our method secures the top rank in all twelve main-text settings. These findings validate the generalizability of our reliability-based calibration, with detailed per-benchmark scores provided in App.~\ref{app:perbench}.
\begin{table}[t]
\centering
\small
\setlength{\tabcolsep}{3.7pt}
\begin{tabular}{@{}lccccccc@{}}
\toprule
\textbf{Variant} & \textbf{SQA} & \textbf{MME} & \textbf{MMB} & \textbf{POPE} & \textbf{VQA\textsuperscript{T}} & \textbf{GQA} & \textbf{Mean} \\
\midrule
Top-$K$ & 88.5 & 1689.8 & 82.0 & 88.4 & 59.7 & 60.4 & 77.2 \\
Arith.  & 88.6 & 1708.5 & 82.6 & 88.5 & 68.1 & 60.4 & 78.9 \\
\textbf{Ours} & 89.0 & 1720.6 & 82.4 & 88.6 & 68.8 & 61.0 & \textbf{79.3} \\

\bottomrule
\end{tabular}
\caption{Fusion-form and selection-structure ablation on \mbox{Qwen3-VL-8B} ($m{=}64$).
Top-$K$: geometric fusion without the DPP (ranks by the same fused quality). Arith.: arithmetic instead of geometric fusion, with the DPP. Ours: geometric fusion with the DPP.} 
\label{tab:form}
\end{table}

\begin{figure*}[t]
  \centering
  \includegraphics[width=0.9\linewidth]{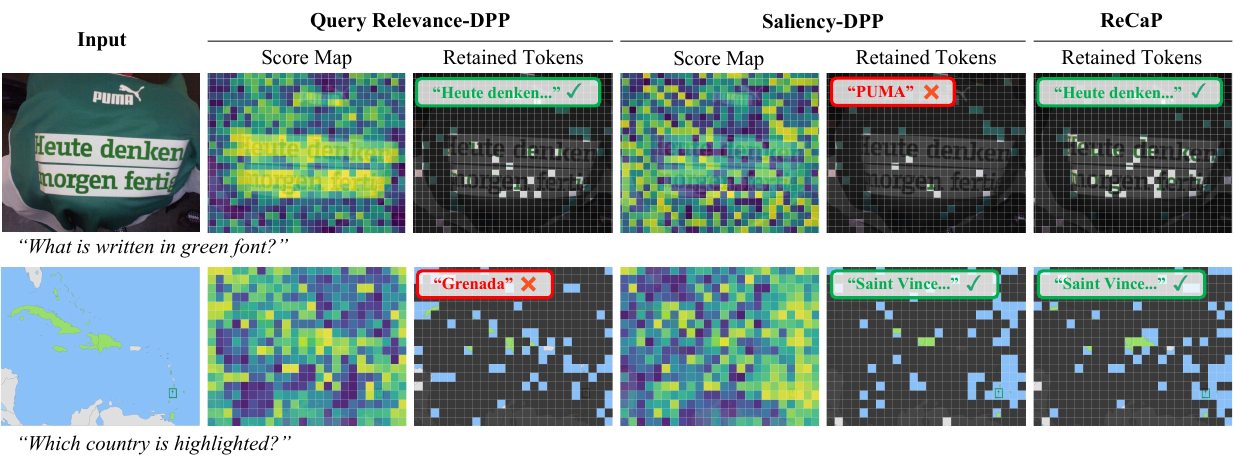}
\caption{Complementary failure modes of single-signal pruning on \mbox{Qwen3-VL-8B} ($m{=}64$). Using conditional-DPP, relying solely on query relevance ($\alpha{=}1$) overlooks implicit visual clues, whereas saliency ($\alpha{=}0$) overemphasizes prominent distractors. \method{} seamlessly fuses both signals to overcome these inherent blind spots and extract the correct tokens.}
  \label{fig:qual}
\end{figure*}

\subsection{Ablation Studies}
\label{sec:ablation}

\subsubsection{Tracking the Model-Specific Optimum}
\label{sec:abl:alpha}
Fig.~\ref{fig:alpha} plots the performance gain over the saliency-only baseline when sweeping the fusion weight $\alpha$ from $0$ (saliency-only) to $1$ (query-relevance-only) at $m{=}64$. 
These non-monotonic curves reveal that relying exclusively on query relevance is not universally optimal. 
Instead, every backbone prefers an interior mixture to either signal alone. Because the exact location of this optimum moves with the backbone, a weight fixed by manual convention inevitably falls off-peak. Our calibrated deployment weights $\alpha=\aucr$ (stars) successfully track these shifting optima, landing exactly at the measured maximum for \mbox{Qwen3-VL-8B} and LLaVA-1.5-7B, and within one grid step for Qwen3-VL-4B and LLaVA-NeXT-7B. 
Thus, measuring query relevance reliability systematically identifies each backbone's optimum, enabling \method{} to establish an effective, model-specific weight via a lightweight calibration step.

\subsubsection{Fusion Form and Selection Structure}
Tab.~\ref{tab:form} isolates the two design choices behind \method{}: how query relevance and saliency are fused into a quality score, and how tokens are selected from it.
The geometric mixture acts as a soft \textsc{and} over the two signals, requiring a surviving token to be justified on both axes, whereas the arithmetic mixture lets a strong score on one signal mask a weak score on the other; its margin is small but consistent, leading on five of the six benchmarks and on the mean.
Selection structure matters more: replacing the DPP with greedy Top-$K$ over the identical fused score costs $\bm{2.1}$ points, almost all of it on a single benchmark, because independent ranking accumulates near-duplicate high-scoring patches and starves the spatial coverage that comprehensive understanding of the image requires.
Scoring tokens well and keeping the retained set non-redundant are therefore complementary contributions rather than substitutes.

\subsection{Analysis}
\subsubsection{Qualitative Samples}
Fig.~\ref{fig:qual} qualitatively demonstrates the fundamentally complementary nature of query relevance and saliency. 
When the queried target is explicitly visible (Fig.~\ref{fig:qual}, top), query relevance accurately localizes the evidence, whereas saliency erroneously concentrates the budget on a visually prominent logo. 
Conversely, when the query relies on implicit visual clues (Fig.~\ref{fig:qual}, bottom), query relevance fails to extract the necessary evidence, whereas saliency selects the visually prominent highlighted region. 
By geometrically fusing these two signals, \method{} counterbalances their blind spots and retains the needed evidence in both cases.
\subsubsection{Present and Absent Objects}
\label{sec:abl:presence}
\begin{table}[t]
\centering
\small
\begin{tabular}{@{}llccc@{}}
\toprule
\textbf{Data} & \textbf{Method} & \textbf{TPR}$\uparrow$ & \textbf{FPR}$\downarrow$ & $\boldsymbol{\Delta}\downarrow$ \\
\midrule
POPE
& CDPruner~\citeyearpar{cdpruner} & \textbf{85.8} & 6.9 & 3.8 \\
& Saliency-only & 79.0 & \textbf{4.1} & 4.9 \\
& \method{}     & 83.7 & 5.8 & \textbf{2.9} \\
\midrule
GQA
& CDPruner~\citeyearpar{cdpruner} & \textbf{82.9} & 14.0 & 10.1 \\
& Saliency-only & 71.9 & \textbf{10.4} & 11.3 \\
& \method{}     & 80.9 & 12.4 & \textbf{7.9} \\
\bottomrule
\end{tabular}
\caption{True-positive rate (TPR, present objects answered as present) and false-positive rate (FPR, absent objects answered as present) on \mbox{Qwen3-VL-8B} at $m{=}32$, for POPE and the existence questions of GQA. $\Delta$ is the percentage of answers that differ from the unpruned model.}
\label{tab:presence}
\end{table}

Tab.~\ref{tab:presence} splits POPE and the existence questions of GQA by whether the queried object is present, on \mbox{Qwen3-VL-8B} at $m{=}32$.
CDPruner, which relies solely on query relevance for every question, detects present objects most often, but it also reports the most absent objects as present, the confirmation bias identified in Sec.~\ref{sec:motivation:failure}.
\method{} shows the opposite trade-off. It gives up part of the true positives for fewer false positives and changes the unpruned model's answers the least.
Saliency-only selection ($\alpha{=}0$) pushes this trade-off further, with the fewest false positives but also the fewest true positives.
Because F1 rewards true positives, CDPruner keeps a small F1 lead on POPE, a benchmark composed solely of balanced object-existence questions. In general benchmarks, however, where query relevance cannot be trusted unconditionally for many questions, \method{} consistently outperforms CDPruner in mean retention at every budget and backbone in Tabs.~\ref{tab:main8b} and~\ref{tab:cross}.

\subsubsection{Efficiency Analysis} 
\label{sec:abl:eff}
Measured on a single NVIDIA A40 GPU at $m{=}32$ (Tab.~\ref{tab:eff}), pruning reduces LLM prefill latency by $\bm{4.5\times}$ on TextVQA, with \method{} yielding the highest accuracy. The only overhead is the SigLIP text tower's memory---identical to CDPruner---which can be safely halved using \texttt{bfloat16} without performance loss (last row). Thus, \method{} achieves superior accuracy at a computational cost comparable to the existing query-aware baseline.

\paragraph{Robustness across Calibration Pools.}
The fusion weight $\alpha$ captures an intrinsic property of the model, demonstrating strong robustness across calibration pools. As detailed in App.~\ref{app:pools}, recomputing $\alpha$ on separate datasets~\cite{llava15,finevision} comprising diverse image--query pairs yields minimal shifts ($\vert\Delta\vert < 0.04$) from our deployed weights. Since performance forms a stable plateau around each optimum (Fig.~\ref{fig:alpha}), these marginal shifts do not degrade performance, confirming the measurement is robust and not overfitted to a specific data distribution.

\begin{table}[t]
\centering
{\small
\setlength{\tabcolsep}{4.6pt}
\begin{tabular}{l rrrrr}
\toprule
\textbf{Method} & \textbf{FLOPs} & \textbf{Prefill} & \textbf{E2E} & \textbf{Mem} & \textbf{Acc} \\
 & (T) & (ms) & (ms) & (GB) & (\%) \\
\midrule
Full ($\sim$743 tokens) & 15.6 & 253.4 & 389.5 & 16.6 & 81.0 \\
\midrule
VisPruner~\citeyearpar{vispruner} & 5.4 & 54.1 & 293.8 & 16.7 & 53.7 \\
CDPruner~\citeyearpar{cdpruner}   & 5.4 & 52.3 & 291.0 & 20.7 & 59.7 \\
\textbf{\method{}}           & 5.4 & 56.1 & 307.5 & 20.7 & \textbf{60.2} \\
\quad w/ bf16 text tower     & 5.4 & 56.1 & 307.5 & \textbf{18.6} & \textbf{60.2} \\
\bottomrule
\end{tabular}}
\caption{Efficiency on \mbox{Qwen3-VL-8B} at $m{=}32$ on the first 1,500 TextVQA questions (\method{} at fixed $\alpha{=}0.5$).
FLOPs and Prefill isolate the LLM prefill stage; E2E additionally includes vision encoding, token selection, and decoding.
The last row stores the SigLIP text tower in \texttt{bfloat16}, cutting peak memory at unchanged accuracy and latency.}
\label{tab:eff}
\end{table}

\section{Conclusion}
In this work, we introduce \method{}, a novel training-free visual token pruning framework for Vision--Language Models. 
We empirically demonstrate that query relevance, fundamentally relied upon by recent methods, is only conditionally reliable, and that its reliability is difficult to predict per instance from signals available before LLM inference. 
To navigate this limitation, we establish that the statistical expectation of its reliability serves as the practical proxy. 
\method{} extracts this expected reliability via a lightweight offline calibration stage and directly deploys it as a global weight to balance the geometric fusion of query relevance and query-agnostic saliency within a conditional DPP. 
Extensive evaluations confirm that our rigorously calibrated approach consistently outperforms state-of-the-art baselines across diverse models, benchmarks, and compression budgets, delivering superior accuracy with minimal overhead to inference efficiency.
By systematically addressing the vulnerabilities of query-driven selection, \method{} establishes a new standard for robust and practical VLM acceleration.




\section*{Acknowledgments}
This work was partly supported by the Institute of Information \& communications Technology Planning \& Evaluation (IITP) grant funded by the Korea government (MSIT) [NO.RS-2021-II211343, Artificial Intelligence Graduate School Program (Seoul National University)], by the National Research Foundation of Korea (NRF) grants funded by the Korea government (MSIT) (No.~2022R1A3B1077720 and No.~2022R1A5A7083908), and by the BK21 FOUR program of the Education and Research Program for Future ICT Pioneers, Seoul National University in 2026. This work was also supported by Mobile eXperience (MX) Business, Samsung Electronics Co., Ltd.

\bibliography{aaai2027}

@inproceedings{chen2018fast,
  author    = {Chen, Laming and Zhang, Guoxin and Zhou, Hanning},
  title     = {Fast Greedy {MAP} Inference for Determinantal Point Process to Improve Recommendation Diversity},
  booktitle = {Advances in Neural Information Processing Systems (NeurIPS)},
  year      = {2018}
}

@inproceedings{cdpruner,
  author    = {Zhang, Qizhe and Liu, Mengzhen and Li, Lichen and Lu, Ming and Zhang, Yuan and Pan, Junwen and She, Qi and Zhang, Shanghang},
  title     = {Beyond Attention or Similarity: Maximizing Conditional Diversity for Token Pruning in {MLLMs}},
  booktitle = {Advances in Neural Information Processing Systems (NeurIPS)},
  year      = {2025}
}

@inproceedings{molchanov2017taylor,
  author    = {Molchanov, Pavlo and Tyree, Stephen and Karras, Tero and Aila, Timo and Kautz, Jan},
  title     = {Pruning Convolutional Neural Networks for Resource Efficient Inference},
  booktitle = {International Conference on Learning Representations (ICLR)},
  year      = {2017}
}

@article{shrikumar2016inputgrad,
  author  = {Shrikumar, Avanti and Greenside, Peyton and Shcherbina, Anna and Kundaje, Anshul},
  title   = {Not Just a Black Box: Learning Important Features Through Propagating Activation Differences},
  journal = {arXiv preprint arXiv:1605.01713},
  year    = {2016}
}

@inproceedings{michel2019heads,
  author    = {Michel, Paul and Levy, Omer and Neubig, Graham},
  title     = {Are Sixteen Heads Really Better than One?},
  booktitle = {Advances in Neural Information Processing Systems (NeurIPS)},
  year      = {2019}
}

@inproceedings{molchanov2019importance,
  author    = {Molchanov, Pavlo and Mallya, Arun and Tyree, Stephen and Frosio, Iuri and Kautz, Jan},
  title     = {Importance Estimation for Neural Network Pruning},
  booktitle = {IEEE/CVF Conference on Computer Vision and Pattern Recognition (CVPR)},
  year      = {2019}
}

@article{wang2025gacd,
  author  = {Wang, Shan and Shen, Maying and Chang, Nadine and Nguyen, Chuong and Li, Hongdong and Alvarez, Jose M.},
  title   = {Mitigating Multimodal Hallucinations via Gradient-based Self-Reflection},
  journal = {arXiv preprint arXiv:2509.03113},
  year    = {2025}
}

@inproceedings{fastv,
  author    = {Chen, Liang and Zhao, Haozhe and Liu, Tianyu and Bai, Shuai and Lin, Junyang and Zhou, Chang and Chang, Baobao},
  title     = {An Image is Worth 1/2 Tokens After Layer 2: Plug-and-Play Inference Acceleration for Large Vision-Language Models},
  booktitle = {European Conference on Computer Vision (ECCV)},
  year      = {2024}
}

@inproceedings{divprune,
  author    = {Alvar, Saeed Ranjbar and Singh, Gursimran and Akbari, Mohammad and Zhang, Yong},
  title     = {{DivPrune}: Diversity-based Visual Token Pruning for Large Multimodal Models},
  booktitle = {IEEE/CVF Conference on Computer Vision and Pattern Recognition (CVPR)},
  year      = {2025}
}

@inproceedings{visionzip,
  author    = {Yang, Senqiao and Chen, Yukang and Tian, Zhuotao and Wang, Chengyao and Li, Jingyao and Yu, Bei and Jia, Jiaya},
  title     = {{VisionZip}: Longer is Better but Not Necessary in Vision Language Models},
  booktitle = {IEEE/CVF Conference on Computer Vision and Pattern Recognition (CVPR)},
  year      = {2025}
}

@inproceedings{vispruner,
  author    = {Zhang, Qizhe and Cheng, Aosong and Lu, Ming and Zhang, Renrui and Zhuo, Zhiyong and Cao, Jiajun and Guo, Shaobo and She, Qi and Zhang, Shanghang},
  title     = {Beyond Text-Visual Attention: Exploiting Visual Cues for Effective Token Pruning in {VLMs}},
  booktitle = {IEEE/CVF International Conference on Computer Vision (ICCV)},
  year      = {2025}
}

@inproceedings{prumerge,
  author    = {Shang, Yuzhang and Cai, Mu and Xu, Bingxin and Lee, Yong Jae and Yan, Yan},
  title     = {{LLaVA-PruMerge}: Adaptive Token Reduction for Efficient Large Multimodal Models},
  booktitle = {IEEE/CVF International Conference on Computer Vision (ICCV)},
  year      = {2025}
}

@inproceedings{crisprune,
  author    = {Liu, Ziniu and Zhou, Shuheng and Liu, Mingqing and Deng, Hao and Zhu, Huijia},
  title     = {{CrisPrune}: Combining Contextual Relevance and Intrinsic Saliency for Efficient Visual Token Pruning in {MLLMs}},
  booktitle = {Findings of the Association for Computational Linguistics: ACL 2026},
  pages     = {13546--13564},
  year      = {2026}
}

@inproceedings{coin,
  author    = {Du, Chenxi and Deng, Yongheng and Liu, Jiani and Zhang, Yujia and Chen, Xi and Ren, Ju},
  title     = {{CoIn}: Coverage and Informativeness-Guided Token Reduction for Efficient Large Multimodal Models},
  booktitle = {IEEE/CVF Conference on Computer Vision and Pattern Recognition (CVPR)},
  year      = {2026}
}

@inproceedings{zhang2025mllmsknow,
  author    = {Zhang, Jiarui and Khayatkhoei, Mahyar and Chhikara, Prateek and Ilievski, Filip},
  title     = {{MLLMs} Know Where to Look: Training-free Perception of Small Visual Details with Multimodal {LLMs}},
  booktitle = {International Conference on Learning Representations (ICLR)},
  year      = {2025}
}

@inproceedings{flamingo,
  author    = {Alayrac, Jean-Baptiste and Donahue, Jeff and Luc, Pauline and Miech, Antoine and Barr, Iain and Hasson, Yana and Lenc, Karel and Mensch, Arthur and Millican, Katherine and Reynolds, Malcolm and Ring, Roman and Rutherford, Eliza and Cabi, Serkan and Han, Tengda and Gong, Zhitao and Samangooei, Sina and Monteiro, Marianne and Menick, Jacob and Borgeaud, Sebastian and Brock, Andy and Nematzadeh, Aida and Sharifzadeh, Sahand and Binkowski, Mikolaj and Barreira, Ricardo and Vinyals, Oriol and Zisserman, Andrew and Simonyan, Karen},
  title     = {Flamingo: a Visual Language Model for Few-Shot Learning},
  booktitle = {Advances in Neural Information Processing Systems (NeurIPS)},
  year      = {2022}
}

@inproceedings{blip,
  author    = {Li, Junnan and Li, Dongxu and Xiong, Caiming and Hoi, Steven C.~H.},
  title     = {{BLIP}: Bootstrapping Language-Image Pre-training for Unified Vision-Language Understanding and Generation},
  booktitle = {International Conference on Machine Learning (ICML)},
  year      = {2022}
}

@misc{llavanext,
  author       = {Liu, Haotian and Li, Chunyuan and Li, Yuheng and Li, Bo and Zhang, Yuanhan and Shen, Sheng and Lee, Yong Jae},
  title        = {{LLaVA-NeXT}: Improved Reasoning, {OCR}, and World Knowledge},
  howpublished = {\url{https://llava-vl.github.io/blog/2024-01-30-llava-next/}},
  year         = {2024}
}

@article{llavaonevision,
  author  = {Li, Bo and Zhang, Yuanhan and Guo, Dong and Zhang, Renrui and Li, Feng and Zhang, Hao and Zhang, Kaichen and Li, Yanwei and Liu, Ziwei and Li, Chunyuan},
  title   = {{LLaVA-OneVision}: Easy Visual Task Transfer},
  journal = {arXiv preprint arXiv:2408.03326},
  year    = {2024}
}

@article{qwen3vl,
  author  = {{Qwen Team}},
  title   = {{Qwen3-VL} Technical Report},
  journal = {arXiv preprint arXiv:2511.21631},
  year    = {2025}
}

@article{gemma3,
  author  = {{Gemma Team}},
  title   = {Gemma 3 Technical Report},
  journal = {arXiv preprint arXiv:2503.19786},
  year    = {2025}
}

@inproceedings{llava,
  author    = {Liu, Haotian and Li, Chunyuan and Wu, Qingyang and Lee, Yong Jae},
  title     = {Visual Instruction Tuning},
  booktitle = {Advances in Neural Information Processing Systems (NeurIPS)},
  year      = {2023}
}

@inproceedings{llava15,
  author    = {Liu, Haotian and Li, Chunyuan and Li, Yuheng and Lee, Yong Jae},
  title     = {Improved Baselines with Visual Instruction Tuning},
  booktitle = {Proceedings of the IEEE/CVF Conference on Computer Vision
               and Pattern Recognition (CVPR)},
  pages     = {26296--26306},
  year      = {2024}
}

@inproceedings{radford2021clip,
  author    = {Radford, Alec and Kim, Jong Wook and Hallacy, Chris and Ramesh, Aditya and Goh, Gabriel and Agarwal, Sandhini and Sastry, Girish and Askell, Amanda and Mishkin, Pamela and Clark, Jack and Krueger, Gretchen and Sutskever, Ilya},
  title     = {Learning Transferable Visual Models From Natural Language Supervision},
  booktitle = {International Conference on Machine Learning (ICML)},
  year      = {2021}
}

@inproceedings{zhai2023siglip,
  author    = {Zhai, Xiaohua and Mustafa, Basil and Kolesnikov, Alexander and Beyer, Lucas},
  title     = {Sigmoid Loss for Language Image Pre-Training},
  booktitle = {IEEE/CVF International Conference on Computer Vision (ICCV)},
  year      = {2023}
}

@inproceedings{fu2025mme,
  author    = {Fu, Chaoyou and Chen, Peixian and Shen, Yunhang and Qin, Yulei and Zhang, Mengdan and Lin, Xu and Yang, Jinrui and Zheng, Xiawu and Li, Ke and Sun, Xing and Wu, Yunsheng and Ji, Rongrong},
  title     = {{MME}: A Comprehensive Evaluation Benchmark for Multimodal Large Language Models},
  booktitle = {Advances in Neural Information Processing Systems (NeurIPS) Datasets and Benchmarks Track},
  year      = {2025}
}

@inproceedings{liu2024mmbench,
  author    = {Liu, Yuan and Duan, Haodong and Zhang, Yuanhan and Li, Bo and Zhang, Songyang and Zhao, Wangbo and Yuan, Yike and Wang, Jiaqi and He, Conghui and Liu, Ziwei and Chen, Kai and Lin, Dahua},
  title     = {{MMBench}: Is Your Multi-modal Model an All-around Player?},
  booktitle = {European Conference on Computer Vision (ECCV)},
  year      = {2024}
}

@inproceedings{yue2024mmmu,
  author    = {Yue, Xiang and Ni, Yuansheng and Zhang, Kai and Zheng, Tianyu and Liu, Ruoqi and Zhang, Ge and Stevens, Samuel and Jiang, Dongfu and Ren, Weiming and Sun, Yuxuan and Wei, Cong and Yu, Botao and Yuan, Ruibin and Sun, Renliang and Yin, Ming and Zheng, Boyuan and Yang, Zhenzhu and Liu, Yibo and Huang, Wenhao and Sun, Huan and Su, Yu and Chen, Wenhu},
  title     = {{MMMU}: A Massive Multi-discipline Multimodal Understanding and Reasoning Benchmark for Expert {AGI}},
  booktitle = {IEEE/CVF Conference on Computer Vision and Pattern Recognition (CVPR)},
  year      = {2024}
}

@inproceedings{lu2022scienceqa,
  author    = {Lu, Pan and Mishra, Swaroop and Xia, Tony and Qiu, Liang and Chang, Kai-Wei and Zhu, Song-Chun and Tafjord, Oyvind and Clark, Peter and Kalyan, Ashwin},
  title     = {Learn to Explain: Multimodal Reasoning via Thought Chains for Science Question Answering},
  booktitle = {Advances in Neural Information Processing Systems (NeurIPS)},
  year      = {2022}
}

@inproceedings{kembhavi2016ai2d,
  author    = {Kembhavi, Aniruddha and Salvato, Mike and Kolve, Eric and Seo, Minjoon and Hajishirzi, Hannaneh and Farhadi, Ali},
  title     = {A Diagram Is Worth a Dozen Images},
  booktitle = {European Conference on Computer Vision (ECCV)},
  year      = {2016}
}

@inproceedings{li2023pope,
  author    = {Li, Yifan and Du, Yifan and Zhou, Kun and Wang, Jinpeng and Zhao, Wayne Xin and Wen, Ji-Rong},
  title     = {Evaluating Object Hallucination in Large Vision-Language Models},
  booktitle = {Conference on Empirical Methods in Natural Language Processing (EMNLP)},
  year      = {2023}
}

@inproceedings{hudson2019gqa,
  author    = {Hudson, Drew A. and Manning, Christopher D.},
  title     = {{GQA}: A New Dataset for Real-World Visual Reasoning and Compositional Question Answering},
  booktitle = {IEEE/CVF Conference on Computer Vision and Pattern Recognition (CVPR)},
  year      = {2019}
}

@inproceedings{singh2019textvqa,
  author    = {Singh, Amanpreet and Natarajan, Vivek and Shah, Meet and Jiang, Yu and Chen, Xinlei and Batra, Dhruv and Parikh, Devi and Rohrbach, Marcus},
  title     = {Towards {VQA} Models That Can Read},
  booktitle = {IEEE/CVF Conference on Computer Vision and Pattern Recognition (CVPR)},
  year      = {2019}
}

@article{liu2024ocrbench,
  author  = {Liu, Yuliang and Li, Zhang and Huang, Mingxin and Yang, Biao and Yu, Wenwen and Li, Chunyuan and Yin, Xu-Cheng and Liu, Cheng-Lin and Jin, Lianwen and Bai, Xiang},
  title   = {{OCRBench}: On the Hidden Mystery of {OCR} in Large Multimodal Models},
  journal = {Science China Information Sciences},
  volume  = {67},
  number  = {12},
  pages   = {220102},
  year    = {2024}
}

@inproceedings{mathew2021docvqa,
  author    = {Mathew, Minesh and Karatzas, Dimosthenis and Jawahar, C. V.},
  title     = {{DocVQA}: A Dataset for {VQA} on Document Images},
  booktitle = {IEEE/CVF Winter Conference on Applications of Computer Vision (WACV)},
  year      = {2021}
}

@misc{lmmseval,
  author       = {{LMMs-Lab Team}},
  title        = {{LMMs-Eval}: Accelerating the Development of Large Multimodal Models},
  howpublished = {\url{https://github.com/EvolvingLMMs-Lab/lmms-eval}},
  year         = {2024}
}

@inproceedings{flashattn,
  author    = {Dao, Tri and Fu, Daniel Y. and Ermon, Stefano and Rudra, Atri and R{\'e}, Christopher},
  title     = {{FlashAttention}: Fast and Memory-Efficient Exact Attention with {IO}-Awareness},
  booktitle = {Advances in Neural Information Processing Systems (NeurIPS)},
  year      = {2022}
}

@misc{finevision,
  author        = {Wiedmann, Luis and
                   Zohar, Orr and
                   Mahla, Amir and
                   Wang, Xiaohan and
                   Li, Rui and
                   Frere, Thibaud and
                   von Werra, Leandro and
                   Gosthipaty, Aritra Roy and
                   Marafioti, Andr\'{e}s},
  title         = {{FineVision}: Open Data Is All You Need},
  year          = {2025},
  eprint        = {2510.17269},
  archivePrefix = {arXiv},
  primaryClass  = {cs.CV}
}

\appendix
\counterwithin*{table}{section}
\counterwithin*{figure}{section}
\renewcommand{\thetable}{\thesection\arabic{table}}
\renewcommand{\thefigure}{\thesection\arabic{figure}}
\setcounter{topnumber}{3}
\setcounter{dbltopnumber}{3}
\setcounter{totalnumber}{5}
\renewcommand{\topfraction}{0.9}
\renewcommand{\dbltopfraction}{0.9}
\renewcommand{\textfraction}{0.07}
\renewcommand{\floatpagefraction}{0.75}
\renewcommand{\dblfloatpagefraction}{0.75}
\raggedbottom
\section*{Appendix}
\noindent
App.~\ref{app:impl} gives the implementation and evaluation details, and
App.~\ref{app:perbench} expands the cross-model comparison of
Tab.~\ref{tab:cross} into per-benchmark scores. Apps.~\ref{app:signals}
and~\ref{app:swap} report the two motivation analyses in full: the search for a
per-input selection-time signal and the stratified contrast between query
relevance and query-agnostic saliency. App.~\ref{app:qual} illustrates both
with qualitative cases. Apps.~\ref{app:pools}--\ref{app:calibalt} examine the
calibration itself: its robustness to the calibration pool, the choice of
calibration target and positive-set threshold, and the use of the measured
weight without a fitted map or a share relative to saliency. Tables and
figures in the appendix are numbered by appendix (Table~A1, C1, \ldots).

\section{Implementation Details}
\label{app:impl}
This appendix expands the implementation summary of Sec.~\ref{sec:exp:setup}. No component outside the backbone's own encoder family is introduced:
query relevance is read from the model's own visual features and the text tower
of that encoder's paired contrastive checkpoint, and nothing is trained or
tuned.

\paragraph{Backbones.}
Tab.~\ref{tab:impl} lists the checkpoints, the text towers, and the unpruned
token counts. Qwen3-VL emits a variable count capped at $2{,}048$ (mean ${\approx}743$ on TextVQA). LLaVA-NeXT runs a fixed $672{\times}672$ anyres
protocol without unpadding, $2{,}880=576+4{\times}576$ over five views with the
budget applied per view (App.~\ref{app:perbench}). Gemma-3 max-pools its
$4{,}096$ patches into $256$ soft tokens, the granularity at which it is
pruned.

\paragraph{Query relevance.}
The whole prompt is embedded, not an extracted object word. On the SigLIP
backbones each visual token, pooled to the granularity the LLM consumes
($2{\times}2$ merge groups for Qwen3-VL, $4{\times}4$ pooling for Gemma-3),
is passed through the paired encoder's attention-pooling head into the shared
vision--text space, and the query through the paired text tower. On the CLIP backbones, the patch tokens are projected by the encoder's own projection and
compared with the CLIP text embedding of the question (long queries segmented
and averaged). In both cases $r_i$ is the cosine similarity of the two
$\ell_2$-normalized vectors, negated on the CLIP backbones: dense patch-level
CLIP similarity anti-localizes, and the positive sign collapses LLaVA-1.5
POPE to $44.8$ average F1. The sign is fixed per encoder family, not per
benchmark.

\paragraph{Saliency.}
Saliency is read from the same vision encoder layer that feeds the LLM and never sees
the query: the attention-pooling head's probe-to-patch attention on the SigLIP
backbones, and the penultimate-layer \textsc{[cls]}-to-patch attention
(self-mass removed, renormalized) on the CLIP backbones, each averaged over
heads and pooled to LLM-token granularity as query relevance is.

\begin{table*}[t]
\centering
\small
\setlength{\tabcolsep}{5pt}
\begin{tabular}{lll r}
\toprule
\textbf{Backbone} & \textbf{Checkpoint} & \textbf{Paired text tower} & \textbf{Tokens} \\
\midrule
\mbox{Qwen3-VL-8B}   & \texttt{Qwen/\mbox{Qwen3-VL-8B}-Instruct}       & \texttt{google/siglip2-so400m-patch16-naflex} & $\leq$2{,}048 \\
Qwen3-VL-4B   & \texttt{Qwen/Qwen3-VL-4B-Instruct}       & \texttt{google/siglip2-large-patch16-256}     & $\leq$2{,}048 \\
LLaVA-1.5-7B  & \texttt{liuhaotian/llava-v1.5-7b}        & \texttt{openai/clip-vit-large-patch14-336}    & 576 \\
LLaVA-NeXT-7B & \texttt{liuhaotian/llava-v1.6-vicuna-7b} & \texttt{openai/clip-vit-large-patch14-336}    & 2{,}880 \\
Gemma-3-4B    & \texttt{unsloth/gemma-3-4b-it}           & \texttt{google/siglip-so400m-patch14-384}     & 256 \\
\bottomrule
\end{tabular}
\caption{Evaluated backbones, the encoder-paired text tower used to embed the
query, and the number of visual tokens before pruning. The text tower is the
text half of the backbone's paired contrastive checkpoint. No image is encoded by that checkpoint's vision transformer. Only its pooling or
projection head is applied, to the backbone's own features.}
\label{tab:impl}
\end{table*}

\paragraph{Normalization and fusion.}
Both scores are min--max normalized per image before entering Eq.~(\ref{eq:pool}): query relevance to $(0,1]$ with a small positive offset so no
token is annihilated by $r^{\alpha}$, saliency with an additive $10^{-3}$ floor
so that $\alpha{=}0$ reproduces the saliency-only selector exactly. A
constant-score image maps to a constant $0.5$, leaving selection to the
diversity term.

\paragraph{Selection.}
The kernel of Eq.~(\ref{eq:kernel}) is built over the
$\ell_2$-normalized tokens the LLM consumes, and the MAP problem Eq.~(\ref{eq:map}) is
solved by fast greedy MAP inference~\cite{chen2018fast}. There is no
quality--diversity trade-off constant. The only free parameter is $\alpha$,
which is measured rather than tuned. Pruning is applied before the LLM, at
prefill only. The selected subset replaces the visual block, its position ids
and, on Qwen3-VL, every DeepStack injection site, so generation sees only $m$
visual tokens.

\paragraph{Calibration.}
The answer influence of Eq.~(\ref{eq:gradinput}) is accumulated over every site at which a
visual token enters the LLM (the projected embeddings plus each DeepStack layer on Qwen3-VL, and a single site elsewhere). The target is the teacher-forced
log-probability of a four-token span of the model's own greedy answer (no ground-truth label, log-softmax in \texttt{float32}), at one forward and one
backward pass per pair. Positives are the top decile of $\hat u_c$ within each
image, and \aucr{} is the macro-average of the per-image rank AUC (ties
averaged) over a pool of $200$ unlabeled pairs from each of the six shared
benchmarks, drawn with a fixed seed. The estimate settles by roughly $50$
images (resample s.d.\ ${\leq}0.016$, and ${\leq}0.008$ at $n{=}200$).

\paragraph{Evaluation protocol.}
Qwen3-VL and Gemma-3 are evaluated with a vendored \texttt{lmms-eval}
fork~\cite{lmmseval} and the LLaVA backbones with the official LLaVA harness,
at batch size $1$ with greedy decoding throughout. Qwen3-VL and Gemma-3 run in
\texttt{bfloat16}, LLaVA in \texttt{float16}, the query-relevance scorer in
\texttt{float32} (the last row of Tab.~\ref{tab:eff} stores it in
\texttt{bfloat16}). The fusion-weight curves of Fig.~\ref{fig:alpha} plot the unweighted mean of
the six shared benchmarks at $m{=}64$ under the conventions of
Tab.~\ref{tab:benchmarks}, with MME rescaled to its $2{,}000$-point maximum as
in the Mean column of Tab.~\ref{tab:form}, minus each curve's own $\alpha{=}0$
value.

\begin{table}[t]
\centering
\small
\setlength{\tabcolsep}{4pt}
\begin{tabular}{llrl}
\toprule
\textbf{Benchmark} & \textbf{Split} & $\boldsymbol{n}$ & \textbf{Metric} \\
\midrule
MME       & test       & 2{,}374  & perception, max 2{,}000 \\
POPE      & test       & 9{,}000  & F1 \\
ScienceQA & test (IMG) & 2{,}017  & accuracy \\
MMBench   & dev (en)   & 4{,}329  & accuracy \\
MMMU      & validation &    900   & accuracy \\
GQA       & testdev    & 12{,}578 & accuracy \\
AI2D      & test       & 3{,}088  & accuracy \\
TextVQA   & validation & 5{,}000  & accuracy \\
OCRBench  & test       & 1{,}000  & OCRBench score \\
DocVQA    & validation & 5{,}349  & ANLS \\
\bottomrule
\end{tabular}
\caption{The ten benchmarks, as evaluated on \mbox{Qwen3-VL-8B}.
MME uses the perception score alone. POPE F1 is punctuation-normalized on the
Qwen and Gemma backbones and averaged over the three splits on the LLaVA
backbones. MMBench accuracy comes from the harness's option matcher. TextVQA
uses the OCR-injected prompt variant, and OCRBench is reported on its
$100$-point scale.}
\label{tab:benchmarks}
\end{table}

\paragraph{Baselines.}
Every baseline shares the backbone, the budget, the harness and the decoding
settings, and all but one prune the visual block before the LLM as \method{}
does, so a row-to-row difference isolates the selection rule.
FastV~\cite{fastv} is the exception: it drops tokens inside the LLM at layer
$2$, ranking them by the attention the last prompt token pays them. DivPrune~\cite{divprune} runs a text-free greedy
max--min over cosine distances between the projected visual tokens.
VisionZip~\cite{visionzip} keeps a dominant set by encoder attention and merges
the remainder into a small set of contextual tokens. VisPruner~\cite{vispruner}
keeps the top half by encoder attention and then drops near-duplicates
iteratively. CDPruner~\cite{cdpruner} selects with a
conditional DPP scored by the same text-tower query relevance we use, with no
saliency term. CrisPrune~\cite{crisprune} scores each token by an equal mix of
query relevance, measured between the projected visual tokens and the LLM
embedding of the instruction, and saliency from the vision encoder's received
attention, and selects with a conditional DPP. CoIn~\cite{coin} mixes
feature-norm saliency with the same kind of instruction alignment and selects
greedily for feature coverage. Both prune before the LLM and are our
reimplementations, as no official code is available, with the hyperparameters
reported in their papers.

The other baselines required three adaptations to the backbones, so their
numbers come from our adapted implementations instead of reruns of the
authors' code. On the SigLIP backbones, VisPruner and VisionZip read the
attention-pooling head's probe in place of the \textsc{[cls]}-to-patch
attention they were published with, since SigLIP has no \textsc{[cls]} token.
Our VisionZip merges on mean-pooled pre-projector features, averages each
target with its members, and picks targets in importance order, whereas the
released code uses attention keys, adds the aggregate, and samples spatially.
CDPruner uses a positive cosine on the SigLIP backbones, where the released
code negates the CLIP cosine. DivPrune and FastV follow their published rules,
with the budget set as a fixed token count instead of a ratio.

\paragraph{Determinism.}
Every reported cell is a single greedy run on one NVIDIA A40 and is
reproducible up to floating-point non-associativity. The one exception is
MMBench answer extraction, which falls back to a random choice when the option
matcher cannot parse the output ($1$--$16$ of $4{,}329$ rows per run on
\mbox{Qwen3-VL-8B}, none on Gemma-3-4B). Because runs are single-seed, the
significance tests in this paper are per-sample paired tests. They quantify
answer-level variation, not seed-level variance.

\section{Per-Benchmark Cross-Model Results}
\label{app:perbench}
\begin{table*}[t]
\begin{minipage}[t]{0.492\textwidth}
\centering
\small
\setlength{\tabcolsep}{2pt}
\renewcommand{\arraystretch}{1.1}
\begin{tabular}{@{}lccccccc@{}}
\toprule
\textbf{Method} & \textbf{MME} & \textbf{POPE} & \textbf{SQA} & \textbf{MMB} & \textbf{VQA\textsuperscript{T}} & \textbf{GQA} & \textbf{Rel.} \\
\midrule
\multicolumn{8}{c}{\textit{Upper Bound, Full Resolution (576 Visual Tokens)}} \\
\midrule
LLaVA-1.5-7B & 1505.1 & 85.9 & 69.5 & 64.3 & 58.3 & 61.9 & 100.0\% \\
\midrule
\multicolumn{8}{c}{\textit{Retain 128 Visual Tokens}} \\
\midrule
FastV & 1441.3 & 72.1 & 68.1 & 63.2 & 56.9 & 55.8 & 93.9\% \\
DivPrune & 1402.0 & 87.0 & 68.5 & 60.7 & 56.0 & 59.3 & 96.5\% \\
VisionZip & 1433.2 & 83.2 & 68.8 & 61.3 & 56.9 & 57.7 & 96.2\% \\
VisPruner & 1423.1 & 84.7 & 69.0 & 60.8 & 57.0 & 58.7 & 96.6\% \\
CDPruner & 1437.2 & 87.6 & 69.0 & 62.3 & 56.2 & 59.8 & 97.8\% \\
\textbf{\method{}} & 1434.3 & 87.0 & 68.6 & 62.4 & 57.3 & 60.0 & \textbf{97.9\%} \\
\midrule
\multicolumn{8}{c}{\textit{Retain 64 Visual Tokens}} \\
\midrule
FastV & 1241.7 & 59.3 & 67.9 & 60.2 & 55.0 & 51.5 & 86.7\% \\
DivPrune & 1340.4 & 85.6 & 68.0 & 59.3 & 54.6 & 57.7 & 94.2\% \\
VisionZip & 1363.3 & 77.0 & 69.0 & 59.4 & 55.5 & 55.1 & 92.7\% \\
VisPruner & 1376.4 & 80.5 & 68.8 & 58.7 & 55.7 & 55.7 & 93.5\% \\
CDPruner & 1403.4 & 87.5 & 68.1 & 60.4 & 55.1 & 58.6 & 96.0\% \\
\textbf{\method{}} & 1415.7 & 86.3 & 68.9 & 61.4 & 56.5 & 58.8 & \textbf{96.8\%} \\
\midrule
\multicolumn{8}{c}{\textit{Retain 32 Visual Tokens}} \\
\midrule
FastV & 995.2 & 37.3 & 66.2 & 51.2 & 51.9 & 46.8 & 74.9\% \\
DivPrune & 1288.8 & 81.4 & 68.7 & 56.7 & 53.0 & 54.9 & 91.2\% \\
VisionZip & 1245.5 & 68.7 & 68.8 & 56.8 & 53.1 & 51.8 & 87.5\% \\
VisPruner & 1220.1 & 73.5 & 68.2 & 57.2 & 53.5 & 52.0 & 88.2\% \\
CDPruner & 1382.8 & 87.8 & 69.3 & 58.8 & 53.2 & 56.9 & 94.8\% \\
\textbf{\method{}} & 1367.4 & 86.1 & 69.3 & 59.4 & 55.2 & 57.1 & \textbf{95.0\%} \\
\bottomrule
\end{tabular}
\caption{Per-benchmark results on \textbf{LLaVA-1.5-7B} over the six shared
benchmarks under three visual-token budgets.}
\label{tab:supp:llava15}
\end{minipage}\hfill
\begin{minipage}[t]{0.492\textwidth}
\centering
\small
\setlength{\tabcolsep}{1.5pt}
\renewcommand{\arraystretch}{1.1}
\begin{tabular}{@{}lccccccc@{}}
\toprule
\textbf{Method} & \textbf{MME} & \textbf{POPE} & \textbf{SQA} & \textbf{MMB} & \textbf{VQA\textsuperscript{T}} & \textbf{GQA} & \textbf{Rel.} \\
\midrule
\multicolumn{8}{c}{\textit{Upper Bound, Full Resolution (2{,}880 Tokens, 5 Views)}} \\
\midrule
LLaVA-NeXT-7B & 1518.5 & 86.8 & 67.6 & 65.4 & 60.3 & 62.5 & 100.0\% \\
\midrule
\multicolumn{8}{c}{\textit{Retain 640 Visual Tokens}} \\
\midrule
DivPrune & 1465.4 & 86.7 & 68.4 & 65.3 & 55.9 & 62.0 & 98.2\% \\
VisionZip & 1466.0 & 86.1 & 68.3 & 65.6 & 60.2 & 61.4 & 99.2\% \\
VisPruner & 1462.3 & 85.9 & 68.4 & 64.5 & 60.0 & 61.2 & 98.7\% \\
CDPruner & 1460.6 & 87.3 & 68.0 & 65.7 & 58.5 & 62.6 & 99.1\% \\
\textbf{\method{}} & 1484.8 & 87.1 & 68.0 & 66.0 & 60.0 & 62.4 & \textbf{99.8\%} \\
\midrule
\multicolumn{8}{c}{\textit{Retain 320 Visual Tokens}} \\
\midrule
DivPrune & 1410.0 & 85.0 & 67.2 & 64.0 & 54.1 & 60.5 & 95.7\% \\
VisionZip & 1409.2 & 82.2 & 67.6 & 62.6 & 58.8 & 59.0 & 95.9\% \\
VisPruner & 1404.2 & 81.3 & 68.6 & 63.4 & 59.0 & 58.8 & 96.1\% \\
CDPruner & 1465.8 & 87.4 & 67.7 & 64.9 & 57.4 & 61.4 & 98.3\% \\
\textbf{\method{}} & 1469.1 & 86.5 & 68.2 & 64.9 & 58.9 & 61.1 & \textbf{98.6\%} \\
\midrule
\multicolumn{8}{c}{\textit{Retain 160 Visual Tokens}} \\
\midrule
DivPrune & 1351.9 & 82.2 & 67.8 & 63.4 & 52.9 & 58.8 & 93.8\% \\
VisionZip & 1325.4 & 74.8 & 67.8 & 58.3 & 56.0 & 55.4 & 90.8\% \\
VisPruner & 1290.1 & 74.9 & 68.5 & 60.0 & 55.9 & 56.0 & 91.1\% \\
CDPruner & 1436.2 & 86.9 & 67.0 & 63.6 & 55.3 & 60.8 & 96.7\% \\
\textbf{\method{}} & 1424.9 & 85.9 & 67.7 & 63.7 & 57.5 & 60.6 & \textbf{97.1\%} \\
\bottomrule
\end{tabular}
\caption{Per-benchmark results on \textbf{LLaVA-NeXT-7B} over the six shared
benchmarks under three visual-token budgets. FastV is omitted: its
public implementation predates LLaVA-NeXT.}
\label{tab:supp:llavanext}
\end{minipage}
\end{table*}

\begin{table*}[t]
\begin{minipage}[t]{0.492\textwidth}
\centering
\small
\setlength{\tabcolsep}{2pt}
\renewcommand{\arraystretch}{1.1}
\begin{tabular}{@{}lccccccc@{}}
\toprule
\textbf{Method} & \textbf{MME} & \textbf{POPE} & \textbf{SQA} & \textbf{MMB} & \textbf{VQA\textsuperscript{T}} & \textbf{GQA} & \textbf{Rel.} \\
\midrule
\multicolumn{8}{c}{\textit{Upper Bound, Full Resolution ($\leq$2{,}048 Visual Tokens)}} \\
\midrule
Qwen3-VL-4B & 1713.8 & 89.1 & 93.4 & 84.1 & 78.0 & 62.5 & 100.0\% \\
\midrule
\multicolumn{8}{c}{\textit{Retain 128 Visual Tokens}} \\
\midrule
FastV & 1638.3 & 88.2 & 91.4 & 83.4 & 63.6 & 60.6 & 95.0\% \\
DivPrune & 1684.5 & 88.9 & 89.8 & 83.5 & 68.9 & 61.5 & 96.7\% \\
VisionZip & 1689.0 & 89.2 & 92.3 & 83.6 & 71.6 & 61.9 & 98.0\% \\
VisPruner & 1668.4 & 89.2 & 92.5 & 83.9 & 69.9 & 62.0 & 97.5\% \\
CDPruner & 1691.1 & 89.4 & 89.7 & 83.1 & 69.0 & 62.2 & 97.0\% \\
\textbf{\method{}} & 1694.9 & 89.4 & 90.7 & 83.8 & 73.2 & 62.4 & \textbf{98.3\%} \\
\midrule
\multicolumn{8}{c}{\textit{Retain 64 Visual Tokens}} \\
\midrule
FastV & 1426.3 & 83.0 & 84.2 & 78.9 & 47.5 & 55.9 & 85.1\% \\
DivPrune & 1595.2 & 86.9 & 86.3 & 81.5 & 62.1 & 59.7 & 92.5\% \\
VisionZip & 1615.8 & 88.1 & 89.8 & 82.7 & 60.3 & 60.0 & 93.5\% \\
VisPruner & 1613.2 & 88.1 & 89.3 & 82.7 & 58.6 & 60.3 & 93.1\% \\
CDPruner & 1688.1 & 89.3 & 86.6 & 81.0 & 63.4 & 61.7 & 94.6\% \\
\textbf{\method{}} & 1715.1 & 89.5 & 88.3 & 81.6 & 68.4 & 61.5 & \textbf{96.4\%} \\
\midrule
\multicolumn{8}{c}{\textit{Retain 32 Visual Tokens}} \\
\midrule
FastV & 1138.2 & 70.1 & 77.0 & 63.6 & 39.3 & 47.5 & 71.6\% \\
DivPrune & 1457.2 & 83.9 & 82.8 & 78.1 & 55.2 & 56.7 & 87.0\% \\
VisionZip & 1497.4 & 85.2 & 85.6 & 79.9 & 50.1 & 55.8 & 87.2\% \\
VisPruner & 1533.1 & 85.7 & 85.5 & 80.8 & 47.8 & 56.9 & 87.6\% \\
CDPruner & 1649.8 & 89.2 & 84.0 & 78.5 & 57.9 & 60.4 & 91.7\% \\
\textbf{\method{}} & 1670.2 & 89.1 & 86.5 & 80.0 & 61.0 & 60.1 & \textbf{93.2\%} \\
\bottomrule
\end{tabular}
\caption{Per-benchmark results on \textbf{Qwen3-VL-4B} over the six shared
benchmarks under three visual-token budgets.}
\label{tab:supp:qwen4b}
\end{minipage}\hfill
\begin{minipage}[t]{0.492\textwidth}
\centering
\small
\setlength{\tabcolsep}{2pt}
\renewcommand{\arraystretch}{1.1}
\begin{tabular}{@{}lccccccc@{}}
\toprule
\textbf{Method} & \textbf{MME} & \textbf{POPE} & \textbf{SQA} & \textbf{MMB} & \textbf{VQA\textsuperscript{T}} & \textbf{GQA} & \textbf{Rel.} \\
\midrule
\multicolumn{8}{c}{\textit{Upper Bound, Full Resolution (256 Visual Tokens)}} \\
\midrule
Gemma-3-4B & 1202.7 & 84.8 & 77.4 & 68.3 & 64.3 & 41.0 & 100.0\% \\
\midrule
\multicolumn{8}{c}{\textit{Retain 128 Visual Tokens}} \\
\midrule
FastV & 1185.1 & 83.2 & 77.5 & 66.9 & 59.8 & 40.1 & 97.6\% \\
DivPrune & 1207.7 & 83.9 & 76.4 & 66.8 & 60.3 & 38.8 & 97.4\% \\
VisionZip & 1202.0 & 81.7 & 75.7 & 66.9 & 61.1 & 38.2 & 96.7\% \\
VisPruner & 1229.9 & 83.4 & 77.0 & 67.0 & 60.9 & 38.5 & 97.8\% \\
CDPruner & 1236.4 & 84.6 & 76.6 & 67.4 & 60.3 & 39.0 & \textbf{98.2\%} \\
\textbf{\method{}} & 1205.0 & 84.0 & 76.8 & 67.6 & 61.2 & 39.0 & 97.9\% \\
\midrule
\multicolumn{8}{c}{\textit{Retain 64 Visual Tokens}} \\
\midrule
FastV & 1098.6 & 78.3 & 76.6 & 64.5 & 50.6 & 38.2 & 91.5\% \\
DivPrune & 1167.3 & 82.8 & 76.3 & 65.7 & 55.4 & 36.9 & 94.2\% \\
VisionZip & 1163.6 & 76.6 & 75.2 & 65.3 & 56.0 & 35.4 & 92.2\% \\
VisPruner & 1190.7 & 80.4 & 76.1 & 65.0 & 54.5 & 35.8 & 93.2\% \\
CDPruner & 1155.7 & 83.7 & 75.6 & 65.5 & 54.9 & 37.0 & 94.0\% \\
\textbf{\method{}} & 1173.2 & 83.6 & 76.3 & 65.8 & 56.8 & 37.2 & \textbf{95.0\%} \\
\midrule
\multicolumn{8}{c}{\textit{Retain 32 Visual Tokens}} \\
\midrule
FastV & 970.4 & 68.3 & 73.6 & 57.9 & 41.4 & 35.2 & 81.9\% \\
DivPrune & 1136.0 & 79.6 & 76.8 & 63.8 & 49.2 & 36.8 & 91.2\% \\
VisionZip & 1105.3 & 69.6 & 74.3 & 64.0 & 49.4 & 35.1 & 87.7\% \\
VisPruner & 1077.6 & 74.9 & 75.6 & 62.7 & 47.8 & 35.3 & 88.0\% \\
CDPruner & 1118.8 & 83.2 & 75.6 & 63.2 & 49.8 & 37.2 & 91.6\% \\
\textbf{\method{}} & 1152.2 & 82.7 & 75.7 & 65.0 & 52.5 & 36.9 & \textbf{93.0\%} \\
\bottomrule
\end{tabular}
\caption{Per-benchmark results on \textbf{Gemma-3-4B} over the six shared
benchmarks under three visual-token budgets.}
\label{tab:supp:gemma4b}
\end{minipage}
\end{table*}

Tabs.~\ref{tab:supp:llava15}--\ref{tab:supp:gemma4b} expand the cross-model
summary of Tab.~\ref{tab:cross} into per-benchmark scores and add
Gemma-3-4B, a backbone not included in Tab.~\ref{tab:cross}. In every table
\method{} runs at that backbone's identity-rule weight $\alpha=\aucr$, and
\textbf{Rel.}\ is mean retention relative to the backbone's full-token upper
bound. Each table follows its model family's standard evaluation protocol
under the conventions of Tab.~\ref{tab:benchmarks}, so scores are
comparable within a table but not across tables.

On LLaVA-NeXT-7B the budget is applied per view (five views of $576$: base
plus a $2{\times}2$ crop grid), so its blocks retain $160$, $320$ and $640$
tokens in total ($32$, $64$ and $128$ per view), the same compression ratios
as on LLaVA-1.5-7B's single $576$-token view ($5.6\%$, $11.1\%$, $22.2\%$).
Every method in that table is evaluated under the same total budget (DivPrune
allocates it across views instead of per view), so the within-table comparison
is unaffected and only the absolute token count differs.

Across the four tables, \method{} attains the best mean retention in every
model--budget setting except Gemma-3-4B at $128$ tokens.


\section{Pre-Inference Signals for Per-Input Reliance on the Query}
\label{app:signals}

Sec.~\ref{sec:motivation:decision} reports that the signals available before
inference separate the inputs on which query relevance helps from those on
which it hurts only weakly. This section gives the setting and the full set
of evaluated signals.

\paragraph{Setting.}
We reuse the two selectors of Sec.~\ref{sec:motivation:failure} (POPE,
\mbox{Qwen3-VL-8B}, $m{=}32$): the
query relevance-guided conditional DPP and the identical DPP with query
relevance disabled. On $n{=}895$ of $9{,}000$ questions exactly one answers
correctly (the query relevance-guided one on $74.1\%$), and we ask how well a
per-instance signal predicts which. Every candidate is computed from the
vision encoder and its paired text tower alone, with no LLM decoding, so any
of them could gate the pruner at deployment.

\paragraph{Signals.}
Tab.~\ref{tab:signals} lists the candidates over the per-token score
vectors $r$ and $s$, whose entries are the $r_i$ and $s_i$ of Sec.~\ref{sec:prelim:relsal}: the sharpness of the query relevance distribution (the score should concentrate when the queried content is present and stay flat when it is absent), its
agreement with saliency (the two views should disagree when the query points
at content that is not there), and image- and query-side controls.

\begin{table*}[t]
\centering
\small
\setlength{\tabcolsep}{4pt}
\begin{tabular}{llr}
\toprule
\textbf{Signal} & \textbf{Definition} & \textbf{AUC} \\
\midrule
Query relevance peakedness          & $\max r-\operatorname{median} r$ & 0.660 \\
Query relevance entropy             & normalized entropy of $r$        & 0.657 \\
Query relevance--saliency agreement & Spearman $\rho(r,s)$             & 0.617 \\
Query relevance top-8 mean          & mean of the eight largest $r$    & 0.609 \\
Query relevance maximum             & $\max r$                         & 0.580 \\
Saliency entropy                    & normalized entropy of $s$        & 0.519 \\
Query length                        & number of words in the query     & 0.506 \\
\midrule
Ground-truth label                  & POPE answer; not pre-inference   & 0.892 \\
\bottomrule
\end{tabular}
\caption{Pre-inference signals evaluated as per-instance reliance gates
(\mbox{Qwen3-VL-8B}, POPE, $m{=}32$, $n{=}895$ instances on which query relevance
changed the answer). AUC is for predicting whether query relevance was
beneficial on that instance, reported direction-free. The last row is the
ground-truth answer, which is not observable before inference and is listed
as a ceiling only. Fig.~\ref{fig:analysis} plots the same values
with $1{,}000$-sample bootstrap intervals.}
\label{tab:signals}
\end{table*}

\paragraph{Convention and validation.}
AUCs are direction-free, $\max(\operatorname{AUC},1-\operatorname{AUC})$, since no
signal's sign was fixed in advance. The convention does not inflate them:
committing directions on training folds and scoring on held-out folds
reproduces the values (peakedness $0.660$, ground-truth label $0.892$), and a permutation
null centers at $0.502$. The deployable signals are weak but not chance-level,
and far below the ground-truth ceiling.

\section{Query Relevance Versus Query-Agnostic Saliency}
\label{app:swap}
Fig.~\ref{fig:analysis} measures query relevance against no
quality signal at all. Here we instead replace the quality term, re-running
the stratified measurement with the same conditional DPP scored by
query-agnostic saliency on the same instances (Tab.~\ref{tab:swap}). A
proposition holds when the queried object, attribute or relation is present in
the image.

\begin{table}[H]
\centering
\small
\begin{tabular}{lrrrr}
\toprule
& \multicolumn{2}{c}{\textbf{Proposition holds}} & \multicolumn{2}{c}{\textbf{Does not hold}} \\
\cmidrule(lr){2-3}\cmidrule(lr){4-5}
\textbf{Question type} & $\boldsymbol{n}$ & $\boldsymbol{\Delta}$ & $\boldsymbol{n}$ & $\boldsymbol{\Delta}$ \\
\midrule
Existence (POPE) & 4{,}500 & $+6.8$  & 4{,}500 & $-2.8$ \\
Existence (GQA)  &   545   & $+11.0$ &   579   & $-3.6$ \\
Attribute (GQA)  & 1{,}030 & $+9.3$  &   907   & $-3.6$ \\
Relation (GQA)   &   441   & $+15.2$ &   328   & $-4.6$ \\
\bottomrule
\end{tabular}
\caption{Accuracy change from scoring the same conditional DPP by query
relevance rather than by query-agnostic saliency (\mbox{Qwen3-VL-8B}, $m{=}32$).
All eight strata are significant at $p<0.01$ (exact McNemar).}
\label{tab:swap}
\end{table}

The reversal across strata persists under this substitution
(Tab.~\ref{tab:swap}), so it is a property of query relevance and not of the
reference selector. In every question family, query relevance is the better
signal when the proposition holds and saliency is the better one when it does
not. Sec.~\ref{sec:method:select} combines the two under a measured reliance
weight for this reason.

Measured against the same quality-free selector, saliency helps when the
proposition holds ($+6.4$ on object existence, $+3.2$ to $+8.6$ on the GQA
families) and stays within $2$ points when it does not, with no significant
change in three of the four families. Query relevance, in contrast, costs
$2.4$ to $6.4$ points in that stratum (Fig.~\ref{fig:analysis}, left).

This asymmetry makes saliency a suitable fallback. Weight withheld from
query relevance moves the budget toward a signal that is close to neutral in
exactly the cases where query relevance hurts.

\section{Qualitative Cases}
\label{app:qual}

\subsection{Flips Behind the Motivation Analysis}
\label{app:qual:flip}
\begin{figure*}[t]
  \centering
  \includegraphics[width=\linewidth]{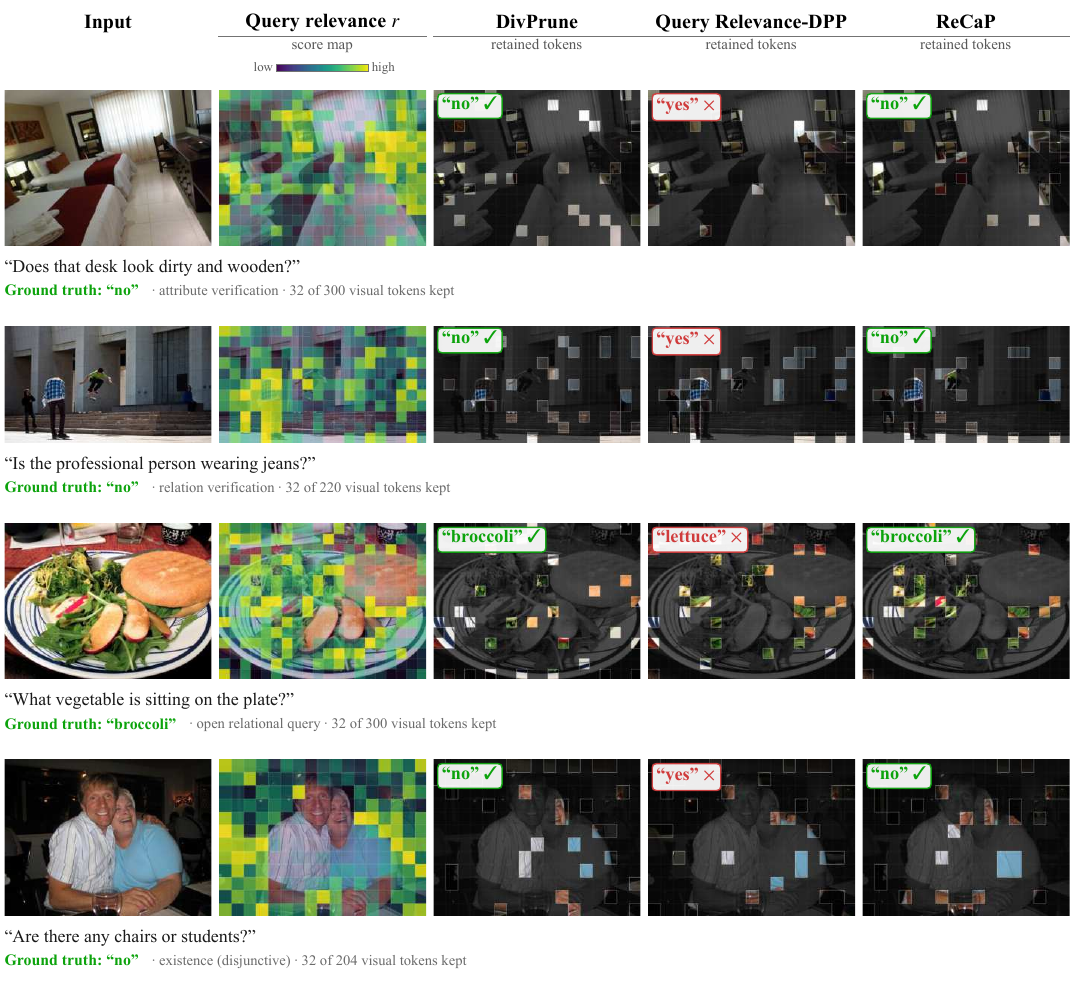}
  \caption{Four flips on \mbox{Qwen3-VL-8B} at $m{=}32$. All three selectors share
  the image, the backbone and the budget. Query Relevance-DPP and \method{} use the same
  conditional-DPP selector and differ only in the quality score of
  Eq.~(\ref{eq:pool}). DivPrune is the published diversity-only baseline, shown here as
  the query-blind reference. Retained tokens are shown in color and pruned ones
  dimmed, and badges give the model's answer under each selection. In each case
  query relevance concentrates on query-named content and prunes the evidence
  that would refute the query's proposition. Recovery rates
  are given in the text.}
  \label{fig:motflip}
\end{figure*}

Sec.~\ref{sec:motivation:failure} shows that adding query relevance to the
selection changes correctness in opposite directions depending on whether the
queried content is present. Fig.~\ref{fig:motflip} illustrates the failure
mode on four GQA question kinds that share one mechanism. The query
relevance map concentrates on the content named in the query, so it keeps the
part of the image consistent with the query's proposition and leaves the
refuting evidence outside the budget. The model then judges the proposition
from tokens that support it. The query-blind DivPrune selector retains the
contradicting evidence and answers correctly, and \method{} retains it as well
while remaining query-aware.

Across GQA, among the instances where the query-relevance-guided selector is
wrong and DivPrune is right, \method{} recovers $318$ of $761$ at $m{=}32$ and
$250$ of $575$ at $m{=}64$. The cases in Fig.~\ref{fig:motflip} were selected
for legibility, preferring instances that \method{} and the unpruned model
both answer correctly.

\subsection{When Each Quality Signal Fails}
\label{app:qual:ablation}
\begin{figure*}[t]
  \centering
  \includegraphics[width=\linewidth]{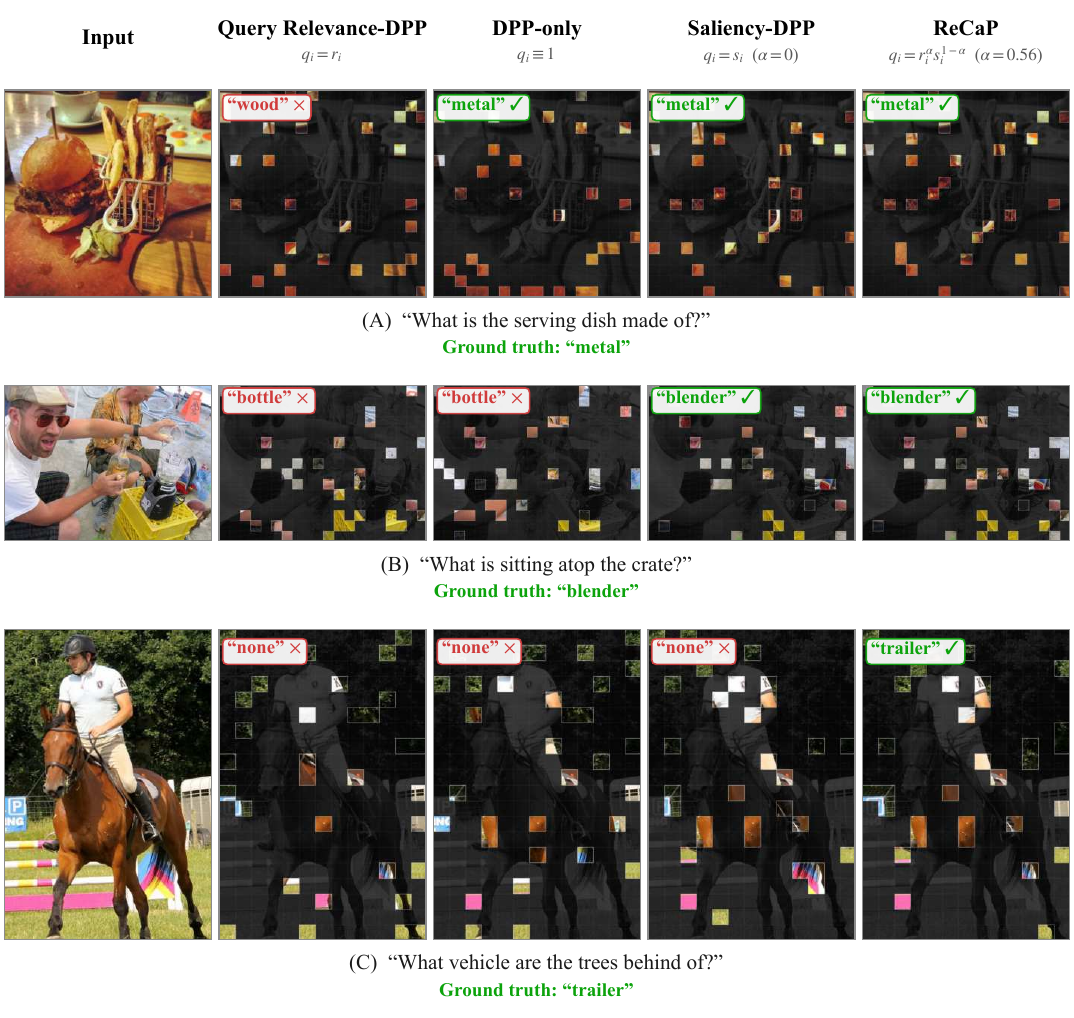}
  \caption{Three GQA cases on \mbox{Qwen3-VL-8B} at $m{=}32$, ordered by how many
  single-signal selectors fail. \textbf{(A)} Query relevance alone fails: it
  spends the budget on the food and keeps too little of the dish the question
  asks about. \textbf{(B)} Query relevance and the quality-free selector
  both fail, and only the saliency-driven variants keep the object on the crate.
  \textbf{(C)} The other three variants answer ``none'', and the
  calibrated mixture is the only variant that retains the vehicle behind the rider.
  Answers are the model's greedy decode under each retained set and are
  identical across two independent runs.}
  \label{fig:qualabl}
\end{figure*}

Sec.~\ref{sec:method:select} motivates the fusion by the complementary failure modes of the
two signals (qualitatively, Fig.~\ref{fig:qual}). Fig.~\ref{fig:qualabl} isolates this with four
variants of one selector, sharing the budget, Gram matrix and greedy MAP
inference and differing only in the quality vector: query relevance alone,
none, saliency alone, and the calibrated mixture.

In (B), the quality-free selector also fails because nothing marks the small
object on the crate, so the miss is not specific to query relevance. In (C),
neither signal alone suffices, and only the geometric mixture, which requires a
token to score well on both signals, retains the evidence.

\section{Robustness of the Calibrated Weight across Calibration Pools}
\label{app:pools}
If $\alpha$ is a property of the backbone, as the method assumes, it should
not depend on the calibration pool (deployed: $200$ pairs from each of the six shared benchmarks, App.~\ref{app:impl}). We therefore recompute it with the
identical estimator on two external pools that share no images with the
evaluation suite (${\approx}1{,}000$ and ${\approx}970$ pairs): the LLaVA-1.5
instruction-tuning mixture (LLaVA-SFT)~\cite{llava15} and FineVision~\cite{finevision},
which draws equal quotas from eight sources.

\begin{table}[tb]
\centering
\small
\setlength{\tabcolsep}{4pt}
\begin{tabular}{lcccc}
\toprule
\textbf{Model} & \textbf{Deployed} $\boldsymbol{\alpha}$ & \textbf{Pool} $\boldsymbol{\alpha}$ & $\boldsymbol{\Delta}$ & \textbf{Perm.}\ $\boldsymbol{p}$ \\
\midrule
\multicolumn{5}{c}{\textit{LLaVA-1.5 SFT mixture} ($n{\approx}1{,}000$)} \\
\midrule
Gemma-3-4B    & 0.460 & 0.455 & $-0.005$ & 0.22 \\
Qwen3-VL-4B   & 0.639 & 0.635 & $-0.004$ & 0.46 \\
\mbox{Qwen3-VL-8B}   & 0.563 & 0.527 & $-0.036$ & $<10^{-4}$ \\
LLaVA-1.5-7B  & 0.683 & 0.699 & $+0.016$ & $<10^{-4}$ \\
LLaVA-NeXT-7B & 0.644 & 0.639 & $-0.005$ & 0.072 \\
\midrule
\multicolumn{5}{c}{\textit{FineVision} ($n{\approx}974$)} \\
\midrule
Gemma-3-4B    & 0.460 & 0.449 & $-0.011$ & 0.012 \\
Qwen3-VL-4B   & 0.639 & 0.609 & $-0.030$ & $<10^{-4}$ \\
\mbox{Qwen3-VL-8B}   & 0.563 & 0.542 & $-0.021$ & $<10^{-4}$ \\
LLaVA-1.5-7B  & 0.683 & 0.684 & $+0.001$ & 0.75 \\
LLaVA-NeXT-7B & 0.644 & 0.644 & $0.000$ & 0.97 \\
\bottomrule
\end{tabular}
\caption{Recomputing the calibrated weight on two external pools. Pool
$\alpha$ uses the estimator of Eq.~(\ref{eq:aucr}) unchanged. Only the image--query pool differs. $\Delta$ is the shift from the deployed weight,
and $p$ is a two-sided permutation test ($10{,}000$ resamples) against the
in-suite per-image reliabilities.}
\label{tab:pools}
\end{table}

Every shift in Tab.~\ref{tab:pools} is below $0.04$ (largest $-0.036$,
\mbox{Qwen3-VL-8B} on LLaVA-SFT), less than one sixth of the $0.25$ sweep-grid step.
For the four backbones swept in Fig.~\ref{fig:alpha}, every shift stays inside
the flat interior of the sweep curve. Both external pools also reproduce the
ordering of all five backbones. Several shifts are statistically significant,
because the per-image permutation test resolves differences far smaller than
those that matter for deployment, so the weights agree within a small margin
rather than exactly.

To check whether these shifts affect accuracy, we deployed both external
weights on \mbox{Qwen3-VL-8B} at $m{=}64$, changing only $\alpha$
(Tab.~\ref{tab:pooldeploy}).

\begin{table*}[t]
\centering
\small
\setlength{\tabcolsep}{5pt}
\begin{tabular}{llcccccc c}
\toprule
$\boldsymbol{\alpha}$ & \textbf{Calibrated on} & \textbf{MME} & \textbf{POPE} & \textbf{SQA} & \textbf{MMB} & \textbf{VQA\textsuperscript{T}} & \textbf{GQA} & \textbf{Rel.} \\
\midrule
--- & \textit{unpruned upper bound} & 1735.6 & 88.3 & 94.6 & 84.6 & 80.4 & 61.8 & 100.0\% \\
\midrule
0.527 & LLaVA-1.5 SFT mixture & 1714.5 & 88.4 & 88.8 & 82.5 & 68.8 & 60.9 & 95.7\% \\
0.542 & FineVision            & 1719.0 & 88.4 & 88.9 & 82.1 & 68.7 & 60.9 & 95.7\% \\
0.563 & \textit{in-suite (deployed)} & 1720.6 & 88.6 & 89.0 & 82.4 & 68.8 & 61.0 & 95.9\% \\
\bottomrule
\end{tabular}
\caption{Deploying each calibration pool's weight on \mbox{Qwen3-VL-8B} at $m{=}64$.
The three runs differ only in $\alpha$, with the same budget, selector, encoder
and harness. Metric conventions follow Tab.~\ref{tab:benchmarks}, and
\textbf{Rel.}\ is mean retention over the six benchmarks.}
\label{tab:pooldeploy}
\end{table*}

The three weights perform alike. Mean retention spans $0.2$ points, and every
per-benchmark difference is below that benchmark's binomial standard error.
The deployed weight scores highest, but by less than the run-to-run noise of a
single seed. On this backbone, the choice of unlabeled calibration corpus
therefore does not change accuracy, although we tested only $m{=}64$ on the six
shared benchmarks.

\section{Attention-Derived Calibration Targets}
\label{app:attngt}
\begin{table*}[t]
\centering
\small
\setlength{\tabcolsep}{3pt}
\begin{tabular}{@{}lcccccccccccc@{}}
\toprule
\textbf{Target} & $\boldsymbol{\alpha}$ & \textbf{MME} & \textbf{POPE} & \textbf{SQA} & \textbf{MMB} & \textbf{MMMU} & \textbf{GQA} & \textbf{AI2D} & \textbf{VQA\textsuperscript{T}} & \textbf{OCRB} & \textbf{DocVQA} & \textbf{Rel.} \\
\midrule
Raw attention & .569 & 1714.0 & 88.6 & 88.9 & 82.3 & 48.4 & 60.9 & 78.2 & 68.7 & 58.0 & \textbf{37.4} & 87.0\% \\
Rel-att & .544 & 1719.7 & 88.4 & 88.9 & 82.0 & 47.8 & 60.9 & \textbf{78.5} & 68.8 & \textbf{58.9} & 37.1 & 86.9\% \\
Grad-att & .553 & 1718.9 & 88.5 & \textbf{89.0} & 82.3 & 48.6 & 60.9 & 78.4 & \textbf{69.0} & 58.6 & 37.3 & \textbf{87.1\%} \\
\textbf{Gradient (ours)} & .563 & \textbf{1720.6} & \textbf{88.6} & \textbf{89.0} & \textbf{82.4} & \textbf{48.8} & \textbf{61.0} & 78.3 & 68.8 & 58.1 & 37.3 & \textbf{87.1\%} \\
\bottomrule
\end{tabular}
\caption{Replacing the calibration target on \mbox{Qwen3-VL-8B} ($m{=}64$), across
the ten benchmarks of Tab.~\ref{tab:main8b}: $\alpha$ is the \aucr{} identity
value obtained when the top-decile calibration positives are defined by each
attention signal (raw last-row attention at an intermediate layer, relative
attention, and gradient-weighted attention \citep{zhang2025mllmsknow}) instead
of by our gradient answer influence. Rel.\ is mean retention over the ten
benchmarks relative to the full-token upper bound (as in Tab.~\ref{tab:main8b}).
All rows give similar accuracy (Rel.\ spread $0.2$) because every
attention-derived weight falls near this model's optimum.}
\label{tab:attngt}
\end{table*}

Since intermediate-layer text-to-visual attention is known to localize the
question-relevant region \citep{zhang2025mllmsknow}, we test whether attention
can replace the answer influence of Eq.~(\ref{eq:gradinput}) as the
calibration target. The top-decile positives entering Eq.~(\ref{eq:aucr}) are
redefined with three attention signals: raw last-row attention, relative
attention (the question map relative to a generic-prompt map), and
gradient-weighted attention $A\odot\operatorname{ReLU}(\partial\log p/\partial
A)$, where $A$ is the last-row text-to-visual attention map. Each resulting
\aucr{} is deployed on \mbox{Qwen3-VL-8B} (Tab.~\ref{tab:attngt}).

All four targets give similar accuracy (Rel.\ spread $0.2$), because their
weights fall inside the flat interior of this model's $\alpha$ curve, not
because the targets are interchangeable. On \mbox{Qwen3-VL-8B}, attention-derived
\aucr{} values fall in a narrow band ($0.53$--$0.62$). Across models they also
vary much less than the gradient-based values (cross-model spread
$0.03$--$0.18$, median $0.09$, versus $0.22$ for the gradient), so they lose the
differences between backbones that calibration relies on. In a broader set of
$16$ attention variants modeled on FastV, SnapKV and H2O, none preserves both
the ordering and the levels of the gradient-based reliability on Gemma-3-4B and
LLaVA-1.5-7B. Against gradient-based values of $0.47$ and $0.69$ from the same
token-level cache, Gemma-3-4B rises to $0.54$--$0.71$ and LLaVA-1.5-7B falls to
$0.40$--$0.64$, consistent with the observations of \citet{vispruner}.

A token-level comparison shows why attention is a poor proxy for use. Raw
attention correlates with answer influence (Spearman $\rho\approx0.55$), but its
query-specific component, relative attention, is nearly uncorrelated with it
($\rho\approx0$). Adding the gradient back gives the highest agreement
($\rho=0.59$), so the calibration signal comes from the gradient factor rather
than from attention itself.

\section{Choosing the Positive Set: Why the Top Decile}
\label{app:decile}
The calibration statistic of Eq.~(\ref{eq:aucr}) scores query relevance against a
binary label: the tokens in the top decile of answer influence. The
construction involves two free choices, the decile threshold itself and the
decision to binarize a continuous influence signal at all, and
Tab.~\ref{tab:decile} measures the effect of each.

\begin{table*}[t]
\centering
\small
\setlength{\tabcolsep}{5pt}
\begin{tabular}{lrccccc cc}
\toprule
& & \multicolumn{5}{c}{\textbf{Positive set = top} $\boldsymbol{\tau}$ \textbf{of answer influence}} & \textbf{Spearman} & \textbf{Deployed} \\
\cmidrule(lr){3-7}
\textbf{Backbone} & $\boldsymbol{n}$ & \textbf{5\%} & \textbf{10\%} & \textbf{15\%} & \textbf{20\%} & \textbf{25\%} & $\boldsymbol{(\rho+1)/2}$ & $\boldsymbol{\alpha}$ \\
\midrule
Gemma-3-4B    & 1{,}200 & 0.453 & 0.465 & 0.477 & 0.483 & 0.488 & 0.499 & 0.460 \\
\mbox{Qwen3-VL-8B}   & 1{,}170 & 0.577 & 0.565 & 0.562 & 0.559 & 0.557 & 0.558 & 0.563 \\
Qwen3-VL-4B   & 1{,}176 & 0.662 & 0.637 & 0.625 & 0.616 & 0.611 & 0.600 & 0.639 \\
LLaVA-1.5-7B  & 1{,}200 & 0.693 & 0.690 & 0.687 & 0.687 & 0.688 & 0.681 & 0.683 \\
\bottomrule
\end{tabular}
\caption{Sensitivity of the calibration statistic to how the positive set is
formed. Columns $5$--$25\%$ recompute \aucr{} with the top $\tau$ of answer
influence as positives. The Spearman column replaces binarization with the
rank correlation between query relevance and answer influence, rescaled as
$(\rho+1)/2$. Values come from token-level caches dumped under a fixed sampling
seed, so the $10\%$ column matches each deployed $\alpha$ to within $0.007$.}
\label{tab:decile}
\end{table*}

\paragraph{The threshold.}
The ordering of the backbones holds at every threshold from $5\%$ to $25\%$.
The levels also move little: the largest departure from the decile value is
$0.027$, about a ninth of the sweep-grid step and half the smallest gap
between backbones ($0.053$). The direction of change is not consistent either,
since widening the positive set raises the statistic on Gemma-3-4B and lowers
it on both Qwen models. Any threshold in this range would therefore move the
deployed weight by less than a ninth of the sweep-grid step.

\paragraph{The binarization.}
The threshold-free alternative, the rank correlation between query relevance
and answer influence rescaled to $[0,1]$, reproduces the ordering and lands
close to the decile values on every backbone (last two columns of
Tab.~\ref{tab:decile}), so the measured reliability is a property of how the
two signals agree, not an artifact of the class boundary. We keep the
binarized form because it poses the question the method cares about: whether
query relevance ranks the tokens that matter above those that do not.

\paragraph{Why answer influence is the target.}
With selection fixed to top-$K$ and only the score varied, answer influence
outperforms query relevance, saliency, and random scores ($92.6$, $92.2$,
$91.6$, and $90.2$ mean retention over the six shared benchmarks on
\mbox{Qwen3-VL-8B} at $m{=}64$). It is therefore the best single offline ranking of
token importance, which is what a calibration target requires. As a selector,
however, it falls short of the diversity-aware methods (\method{} reaches
$95.9$), so answer influence serves only as the calibration reference and
never enters the pruning loop.

\section{Deploying the Measurement Raw}
\label{app:calibalt}
The deployed rule uses the measured \aucr{} of Eq.~(\ref{eq:aucr})
directly as the fusion weight, and the sweeps of Fig.~\ref{fig:alpha} place that weight at or within one grid step of each measured optimum.
We also considered a fitted alternative, regressing the benchmark sweep argmax
on \aucr{} over $18$ cells (Gemma-3-4B, Qwen3-VL-4B, and LLaVA-1.5-7B, each on
six benchmarks), which gives $\hat\alpha = 1.263\,\aucr - 0.320$. We do not
use it for two reasons. First, its two constants are fitted to benchmark
argmaxes, which reintroduces the per-benchmark tuning that the identity rule
avoids, and its in-sample fit (two parameters, three model-level points) says
nothing about transfer. Second, it fails even in sample, predicting $0.54$ for
LLaVA-1.5 because reliability rises only from $0.639$ to $0.683$ while the
coarse-grid optimum jumps from $0.50$ to $0.75$. The fit does confirm the
direction of the relation. Across the $18$ cells, reliability and the optimum
correlate at Spearman $+0.60$ ($p{=}0.009$), the three models are ordered
identically, and the held-out \mbox{Qwen3-VL-8B}, predicted at $\hat\alpha{=}0.39$
before its sweep, falls inside the measured coarse-grid plateau of
$0.25$--$0.50$ (the finer sweep of Fig.~\ref{fig:alpha} peaks at the deployed
$0.563$). Any monotone map preserves this ordering, and fitting one only adds a
level correction, which would bring back benchmark tuning. We therefore use the
measured value directly.

\paragraph{Weighing the reliability of saliency as well.}
The identity rule measures only how well query relevance tracks the
influential tokens. A natural alternative also measures saliency with the
same statistic, $A_s$, and gives query relevance its share of the two,
$\alpha=A_r/(A_r+A_s)$ with $A_r=\aucr$. Saliency tracks answer influence
about as well as query relevance on \mbox{Qwen3-VL-8B} ($A_s=0.567$ versus
$A_r=0.563$) and better on LLaVA-1.5-7B ($0.758$ versus $0.683$), so this
share lowers the weight to $0.499$ and $0.474$, respectively.
Tab.~\ref{tab:calibalt:rel} compares the two weights at $m{=}64$. The
measured \aucr{} scores higher in three of the four comparisons, by up to
$0.58$ points, and lower once, by $0.23$ points on TextVQA with
LLaVA-1.5-7B. Measuring saliency as well therefore does not improve on the
simpler rule in this test, although the test covers only two backbones and
two benchmarks.

\begin{table}[H]
\centering
\small
\begin{tabular}{@{}llccc@{}}
\toprule
\textbf{Model} & \textbf{Benchmark} & \textbf{Direct} & \textbf{Relative} & $\boldsymbol{\Delta}$ \\
\midrule
\mbox{Qwen3-VL-8B}  & POPE    & 88.58 & 88.33 & $+0.25$ \\
             & TextVQA & 68.80 & 68.63 & $+0.17$ \\
\midrule
LLaVA-1.5-7B & POPE    & 86.34 & 85.76 & $+0.58$ \\
             & TextVQA & 56.47 & 56.70 & $-0.23$ \\
\bottomrule
\end{tabular}
\caption{Deployed weight $\alpha=\aucr$ (Direct) versus the relative
reliability $\alpha=A_r/(A_r+A_s)$ (Relative) at $m{=}64$, with
$\Delta=\text{Direct}-\text{Relative}$.}
\label{tab:calibalt:rel}
\end{table}


\end{document}